\documentclass[11pt]{article}
\IfFileExists{lmodern.sty}{\usepackage{lmodern}}{}
\usepackage[T1]{fontenc}
\makeatletter
\@ifpackageloaded{lmodern}{%
  \fontencoding{T1}\fontfamily{lmr}\selectfont
  \DeclareFontShape{T1}{lmr}{b}{sc}{<->ssub*lmr/bx/n}{}%
  \DeclareFontShape{T1}{lmr}{bx}{sc}{<->ssub*lmr/bx/n}{}}{}
\makeatother
\usepackage[utf8]{inputenc}
\usepackage[margin=2.5cm]{geometry}
\usepackage{setspace}
\usepackage{etoolbox}
\AtBeginEnvironment{table}{\singlespacing}
\AtBeginEnvironment{figure}{\singlespacing}
\makeatletter\renewcommand\paragraph{\@startsection{paragraph}{4}{\z@}{1.75ex \@plus .5ex \@minus .2ex}{-1em}{\normalfont\normalsize\bfseries}}\makeatother
\AtBeginEnvironment{thebibliography}{\hbadness=10000\setlength{\bibsep}{0pt plus 0.3pt}}
\usepackage{amsmath,amssymb,amsthm,mathtools}
\usepackage{booktabs}
\usepackage{pifont}
\usepackage{array}
\usepackage{xcolor}
\usepackage{graphicx}
\usepackage{enumitem}
\usepackage{float}   %
\usepackage[colorlinks=true,linkcolor=blue!50!black,citecolor=blue!50!black,urlcolor=blue!50!black]{hyperref}
\usepackage{algorithm}
\usepackage{algpseudocode}
\usepackage{tikz}
\usetikzlibrary{shapes.geometric,arrows.meta,positioning,calc}
\usepackage[round]{natbib}
\newtheorem{theorem}{Theorem}[section]
\newtheorem{proposition}[theorem]{Proposition}
\newtheorem{lemma}[theorem]{Lemma}

\newtheorem{definition}[theorem]{Definition}
\newtheorem{assumption}[theorem]{Assumption}
\theoremstyle{remark}

\newcommand{\E}{\mathbb{E}}
\newcommand{\R}{\mathbb{R}}
\newcommand{\X}{\mathcal{X}}
\newcommand{\XiSet}{\Xi}
\newcommand{\HV}{\mathrm{HV}}
\newcommand{\CVaR}{\mathrm{CVaR}}
\newcommand{\VaR}{\mathrm{VaR}}
\newcommand{\MVaR}{\mathrm{MVaR}}
\newcommand{\RHV}{H}
\newcommand{\refpoint}{y^{\mathrm{ref}}}
\newcommand{\dimH}{\dim_{\mathcal H}}
\newcommand{\Hm}{\mathcal H^{M-1}}
\newcommand{\PSHI}{\textup{\textsc{PSHI}}}
\newcommand{\PSHIE}{\textup{\textsc{PSHI-E}}}
\newcommand{\PSHIC}{\textup{\textsc{PSHI-CVaR}}}
\newcommand{\PSHIJcs}{\PSHI-J\ensuremath{_{\mathrm{cs}}}}
\newcommand{\MARS}{\textup{\textsc{MARS}}}
\newcommand{\cM}{c_M}
\DeclarePairedDelimiter{\pos}{(}{)_+}

\title{\textbf{Probabilistic Robust Multi-Objective Bayesian Optimization via Path-wise Risk Measures of the Realized Front}}
\author{Alireza Hosseinzadeh$^{a,*}$ \and Mauricio A.\ \'Alvarez$^{a}$ \and Richard Allmendinger$^{a}$\\[4pt]
\small $^{a}$The University of Manchester, Oxford Road, Manchester M13 9PL, United Kingdom\\[2pt]
\small $^{*}$Corresponding author. E-mail: alireza.hosseinzadeh@manchester.ac.uk}
\date{}

\begin{document}
\maketitle

\begin{abstract}
Real-world optimization often involves multiple conflicting objectives that are highly sensitive to input perturbations and requires risk-averse guarantees. For expensive black-box objectives, Bayesian optimization is widely used, and its probabilistic robust multi-objective form commonly scores a set of designs by the hypervolume of the union of their multivariate value-at-risk (MVaR) sets. This study identifies two limitations of that score. Points within a single MVaR set are thresholds met by different noise draws, so its hypervolume is not a quantile of any realized volume, and the union combines outcomes that do not occur jointly. Furthermore, when the noise has fewer dimensions than the objectives, almost all MVaR thresholds are unattainable at almost every risk level. To address these issues, we introduce a path-wise measure that implements all designs under joint realizations and applies a lower-tail risk functional to the hypervolume of the realized Pareto fronts. A unified representation shows that, under conditional value-at-risk, existing scores bound ours from below. The associated acquisition function is a one-dimensional expected improvement relative to realized incumbents on posterior sample paths and is differentiable almost everywhere. On 45 problems, the variant tailored to each noise coupling (independent, common shock or a hybrid shared factor) ranked highest among the risk-averse methods of a field of up to 41. Under independent noise, it matched the reference method at one-fifth of its runtime and led in all six configurations with unattainable thresholds. It outperformed the reference method under the common shock and the shared factor.

\end{abstract}

\section{Introduction}
\label{sec:intro}

In recent years, multi-objective Bayesian optimization (MOBO) \citep{garnett2023} has become a widely used approach for the optimization of several competing black-box functions in situations where evaluations are costly. Recent applications include aeronautical design \citep{bartoli2025}, battery thermal management \citep{cho2025}, metamaterials \citep{kang2025}, alloy development \citep{mamun2025}, directed energy deposition \citep{sousa2025} and drilling trajectories \citep{xu2025}. In such applications, however, the inputs are subject to an uncertainty that cannot be avoided, and this uncertainty violates two of the assumptions that are made for the Gaussian processes (GPs) \citep{williams2006} that are used as surrogates in most Bayesian optimization methods \citep{shahriari2015}, namely that the inputs are deterministic and that the output noise is homoscedastic. Typical examples are drifting operating conditions \citep{lam2016,corlu2020}, manufacturing tolerances \citep{reis2015}, settings that cannot be implemented exactly \citep{stinstra2008robust,ouyang2017new}, errors in measurements and models \citep{psaros2023} and uncertain feasibility \citep{riedmaier2021}. In the freeze-drying of biopharmaceuticals, for example, the shelf temperature and the chamber pressure are set for the drying, but the resistance of the product and the transfer of heat vary from batch to batch \citep{mortier2016,xie2019}, and biomanufacturing processes in general have a high inherent stochasticity \citep{xie2023stochastic}. A higher shelf temperature shortens the drying, but if the temperature of the product exceeds a critical value, the product is damaged and the batch is lost \citep{daulton2022mars}. For the optimizer, these uncertainties are aleatory, as none of them can be reduced during the run. An optimizer that ignores them even tends to amplify their effect, because it is attracted by sharp optima, such as the high temperature of this example, from which the realized designs fall off \citep{beyer2007}.

In this paper, robustness is understood in a probabilistic sense. It is important to distinguish probabilistic robustness from adversarial robustness, where the noise is chosen by an opponent from a given set \citep{gabrel2014recent}, and from distributional robustness, where the distribution of the noise itself is uncertain \citep{shapiro2021tutorial,lotfi2018robust,kuhn2025distributionally}. Probabilistic robustness is also different from stochastic optimization, in which the expected outcome is optimized and no guarantee is given for the bad cases, such as the lost batches of the example \citep{shapiro2021tutorial}.

There are two main reasons why this problem is difficult. The first reason is the input noise. Although a design $x$ is chosen, what is actually built is a perturbed version $T(x,\xi)$, where the perturbation $\xi$ is assumed to follow a known distribution. As a consequence, the outcome $f(T(x,\xi))$ is a random quantity, and an optimizer can only rank the designs if this outcome is summarized by one number. In single-objective robust optimization, this number is usually a univariate risk measure that comes with a probabilistic guarantee. One example is the value-at-risk (VaR) at level $\alpha$, $\VaR^-_\alpha[Z]=\sup\{z: P(Z\ge z)\ge\alpha\}$, which is the performance that is reached in a fraction $\alpha$ of the realizations. A coherent alternative is the lower-tail conditional value-at-risk (CVaR), which is the mean over the worst $1-\alpha$ fraction \citep{artzner1999,rockafellar2000}.

The second reason is that there are several objectives, which are conflicting and incommensurable. In the a posteriori setting, the decision maker chooses a trade-off only after the optimization has been completed \citep{branke2008}, and the optimizer therefore has to return a whole set of non-dominated robust representatives instead of one design, i.e., a robust Pareto front. The quality of such a set has to be measured by an indicator, and in this paper the hypervolume indicator is used, because it is one of the few unary indicators that are known to be strictly Pareto-compliant \citep{knowles2006tutorial}. For several objectives, the value-at-risk is extended by the multivariate value-at-risk (MVaR) of \citet{prekopa2012}, which is the set of thresholds that are dominated by the outcome of a design with probability at least $\alpha$, and \citet{daulton2022mars} evaluate a collection of designs by the hypervolume of the union of the MVaR sets of its designs. In this paper, we argue that this score is not correct, and that the reason for this is a structural one. The points of a single MVaR set, and by extension those of the union, are not realized together, and in some cases the MVaR thresholds are not realized at all. For this reason, we propose a different measure, together with an acquisition function that is consistent with it and can be optimized at a low cost.

An MVaR threshold is a point $z\in\R^M$ that is dominated by the outcome $f(T(x,\xi))$ with probability at least $\alpha$. Such a threshold describes the distribution of the outcome, but in general it is not an outcome itself, as will be shown more precisely in Section~\ref{sec:realizability}. When the hypervolume of MVaR sets is used as a score, two problems occur. The first of these problems does not depend on the dimension of the noise. Since the points of the MVaR set of one design are met by different draws, the probability that the whole region which is measured is dominated by one realization is smaller than $\alpha$ (Proposition~\ref{prop:single}). Consequently, the hypervolume of an MVaR set is not the $\alpha$-quantile of any realized volume, and with several designs the union pools, in addition, outcomes that belong to different realizations. The second problem depends on the dimension. This can be seen from the example of a design with three objectives and only one tolerance. The outcomes of this design form a curve in the objective space, but the region that is measured is limited by a surface of thresholds, of which a curve can only cover a null set. In general, the outcomes are the image of the noise support under a Lipschitz map and have at most its dimension $r$ \citep{falconer2003}, while the bounding thresholds have dimension $M-1$. If $r<M-1$, almost no threshold is therefore an outcome, and if $r=M-1$, which is the case for every bi-objective problem with scalar-effective noise, this holds at almost every risk level. In these cases, the hypervolume of an MVaR set measures a region whose boundary consists, up to a null set, of points that will never be observed. When $r\ge M$, the thresholds can be attained one at a time, but the first problem remains.

In our view, what can be promised to a decision maker is the hypervolume of the front that is obtained in the bad cases. To make this more precise, suppose that the designs $X=\{x_i\}$ are built with independent perturbations $\xi_i$. In this case, the realized-front hypervolume $\RHV(X;\xi)=\HV(\{f(T(x_i,\xi_i))\};\refpoint)$ is a scalar random variable, and its lower-tail conditional value-at-risk at level $\alpha$, i.e., the mean hypervolume over the worst $(1-\alpha)$ fraction of builds, is used as the robust value of the collection (Section~\ref{sec:measure}). All points that contribute to this value are attained, the outcomes that are scored together have actually occurred together, and the risk functional is coherent. Since the same $\alpha$ is used as for MVaR, the measure answers the question that MVaR was meant to answer, namely what can be promised in a fraction $\alpha$ of the builds (nine builds out of ten when $\alpha=0.9$). The expectation of the same random variable, which we call the path-averaged robust hypervolume, is obtained in the risk-neutral limit $\alpha\to0$.

A measure that is built on the hypervolumes of realized fronts is useful in Bayesian optimization only if its acquisition function can be optimized at a low cost. This is not obvious, because the hypervolume is expensive to compute, and the gradients of the acquisition functions that are based on it vanish over large regions \citep{ament2023}. The difficulty can be overcome with the help of an identity of \citet{deng2019approximating} and \citet{zhang2020random}, which writes the hypervolume as an expectation, over random directions, of the largest scalarized outcome. If this identity is applied to the \emph{realized} front, the robust value becomes the expectation of a scalar random variable, and the addition of a design increases it by a one-dimensional expected improvement with a random incumbent (Section~\ref{sec:scalarization}). The resulting acquisition function is called path-wise scalarized hypervolume improvement (\PSHI). It is estimated on posterior sample paths, and only one perturbation is needed per path and design (Section~\ref{sec:pshi}). Although its target is a hypervolume, it can be optimized in the same way as any scalarized expected improvement. The method of \citet{daulton2022mars}, which is called \MARS\ (MVaR approximation via random scalarizations) and serves as our reference, belongs to the same family. With the help of the identity, we can therefore explain why \MARS\ works well and also what its limitations are.

The paper makes three contributions.
\begin{enumerate}[nosep]
\item A path-wise robustness measure is defined (Definition~\ref{def:rhv}). In a build, all designs of a collection are implemented under one draw of the implementation noise, and the build is scored by the hypervolume of its front. The value of the collection is then given by a lower-tail risk functional $\rho$ of this hypervolume over builds. With the help of known radial forms \citep{daulton2022mars,tu2024random,tu2025scalarisation}, the union-of-MVaR score $U_\rho$, a direction-wise certificate $Q_\rho$ and the proposed measure $J_\rho$ are written as one formula, the three differing only in the order in which the maximum over designs, the average over directions and the risk over the noise are taken, so that $U_\rho\le Q_\rho\le J_\rho$ holds for coherent $\rho$ (Theorems~\ref{thm:radial} and~\ref{thm:commutation}). Only $J_\rho$, which takes the risk last, scores something that actually occurs.
\item It is proved that the hypervolume of the MVaR set of a design is not the $\alpha$-quantile of any realized volume, since its thresholds are met by different draws (Proposition~\ref{prop:single}). If the implementation noise has fewer dimensions than there are objectives, almost no point on the boundary of the region that is measured by this hypervolume is the outcome of a realization. For $r<M-1$ this holds at every risk level (Theorem~\ref{thm:support}), and for $r=M-1$ at almost every level (Theorem~\ref{thm:generic}).
\item It is shown that, by means of the hypervolume-scalarization identity, the measure can be written as the expectation of a scalar, and that its greedy step is a one-dimensional expected improvement on posterior sample paths (Theorem~\ref{thm:identity}, Proposition~\ref{prop:gain}). The resulting acquisition function, \PSHI, never computes a hypervolume exactly. \PSHI\ is the exact greedy step of its target (Proposition~\ref{prop:consistency}) and is differentiable almost everywhere (Proposition~\ref{prop:diff}), and \MARS\ is found to belong to the same family, as a single direction of the wrong degree (Section~\ref{sec:scalarization}). A greedy guarantee is given for the risk-neutral form (Theorem~\ref{thm:guarantee}). No greedy ratio exists for the risk-averse forms, but the risk-neutral form is a $(1-\theta)(1-e^{-1})$-approximation to their optimum, where $\theta$ denotes the risk premium of the collection that it returns (Theorems~\ref{thm:noratio} and~\ref{thm:premium}). In the experiments, \PSHI-J performs comparably to \MARS\ on the path-wise measure on the $45$ problems on which \MARS\ can be run, while it requires a fifth of the time per run, and under independent noise it has the higher mean on all six configurations in which MVaR thresholds are unattainable. A second lesson of the experiments concerns the noise coupling. It was found that under each of the three couplings the best-ranked risk-averse method was the form that had been built for this coupling, and therefore the coupling that is assumed by an acquisition should be the same as the one that is applied by the yardstick (Section~\ref{sec:experiments}).
\end{enumerate}

The remainder of the paper is organized as follows. After a review of related work in Section~\ref{sec:related} and of the setting in Section~\ref{sec:setting}, it is shown in Section~\ref{sec:realizability} which MVaR thresholds a design can realize. The realized-front measure is defined in Section~\ref{sec:measure}, and its scalarization and radial representations are derived in Sections~\ref{sec:scalarization} and~\ref{sec:radial}. Section~\ref{sec:pshi} is devoted to \PSHI\ and its guarantees, and Section~\ref{sec:experiments} to the experiments, whose results and limitations are discussed in Section~\ref{sec:discussion}. Section~\ref{sec:conclusion} concludes the paper and indicates directions for future research. The proofs are collected in Appendix~\ref{app:proofs}.

\section{Related work} \label{sec:related} %

In this section, the work that is closest to ours, namely probabilistic robust multi-objective Bayesian optimization under input noise, is reviewed in some detail, whereas the adjacent lines of work are discussed only briefly at its end. In Table~\ref{tab:related}, the methods are classified by the source of the uncertainty, the robust target and the multi-objective mechanism. For each of them, the last three columns indicate the role played by the hypervolume (HV), whether the robust summary is realizable (R) and whether the hypervolume is aggregated path-wise (PW), these being the three properties for which the measure of Section~\ref{sec:measure} has been designed.

\begin{table}[tbp]
\centering\scriptsize
\caption{Multi-objective Bayesian optimization methods that are closest to this paper. In the column HV it is indicated whether the hypervolume drives the acquisition (acq.), enters only the evaluation (eval.) or plays no role (--). A method is marked in the column R if every outcome scored by its robust summary is attained by some realization, and in the column PW if the hypervolume is aggregated across the designs for each realization of the noise, ``mean'' meaning that this is done in expectation only. A dash in either of these two columns signifies that the property does not apply, either because the summary is not an outcome or because there is no perturbation law. EHVI denotes the expected hypervolume improvement, and VaR and CVaR denote the value-at-risk and the conditional value-at-risk.}
\label{tab:related}
\setlength{\tabcolsep}{3pt}
\begin{tabular}{@{}>{\raggedright\arraybackslash}p{2.7cm}>{\raggedright\arraybackslash}p{2.55cm}>{\raggedright\arraybackslash}p{3.3cm}>{\raggedright\arraybackslash}p{4.15cm}ccc@{}}
\toprule
Method & Uncertainty & Robust target & Multi-objective mechanism & HV & R & PW \\
\midrule
\MARS\ \citep{daulton2022mars} & input noise, known law & MVaR set at level $\alpha$ & random Chebyshev VaR scalarizations, union-MVaR evaluation & eval. & \ding{55} & \ding{55} \\
\citet{qing2023robust} & input noise, known law & Bayes risk (mean vector) & robust Gaussian process with EHVI and active learning & acq. & \ding{55} & \ding{55} \\
\citet{rivier2022sabba} & uncertain parameters, constraints & per-design mean, variance, worst case or quantile & error boxes, boxed dominance and refinement & -- & \ding{55} & \ding{55} \\
\citet{inatsu2024bounding} & environmental variable, known law & per-objective risk measures, VaR and CVaR among them & credible-band boxes and distance to the pessimistic front & -- & \ding{55} & \ding{55} \\
ERGO, ERGO-II \citep{wauters2022ergo,wauters2024ergoii} & Gaussian input noise & mean and variance of each objective & Euclidean expected improvement (ERGO), EHVI (ERGO-II) & acq.\ (II) & \ding{55} & \ding{55} \\
\citet{tu2025scalarisation} & uncertain parameters, known law & hypervolume of per-design, per-direction CVaRs & hypervolume improvement with an upper confidence bound & acq.+eval. & \ding{55} & \ding{55} \\
\citet{binois2015quantifying} & surrogate posterior & random Pareto front (attainment function) & conditional simulations of fronts & -- & -- & \ding{55} \\
\citet{trappler2025conditional} & environmental variable, known law & probability of being Pareto-optimal on the conditional front & profile and integrated EHVI on the joint space of designs and noise & acq. & \ding{51} & mean \\
\citet{trappler2026expected} & environmental variable shared by all designs & expected hypervolume of a set under one draw & stochastic-gradient set optimization and stochastic EHVI & acq.+eval. & \ding{51} & mean \\
\citet{daulton2021parallel}, \citet{ament2023} & output noise & risk-neutral latent objectives & noisy (log-)EHVI & acq. & -- & \ding{55} \\
\citet{rojasgonzalez2020multiobjective,rojasgonzalez2025biobjective} & output noise & risk-neutral latent objectives & stochastic kriging, ranking and selection & -- & -- & \ding{55} \\
\midrule
This paper (\PSHI) & input noise, known law & lower-tail risk of the realized-front hypervolume & scalarized expected improvement on posterior sample paths & acq.+eval. & \fbox{\ding{51}} & \fbox{\ding{51}} \\
\bottomrule
\end{tabular}
\end{table}

\paragraph{Robust summaries per design.} The comparator that is closest to our method is \MARS\ \citep{daulton2022mars}, in which the MVaR set at level $\alpha$ is approached through random Chebyshev scalarizations of the value-at-risk, the evaluation being made by the union-of-MVaR hypervolume (Section~\ref{sec:intro}). In the robust multi-objective Bayesian optimization framework of \citet{qing2023robust} for input uncertainty (RMOBO-IU), the Bayes risk, i.e., the vector of the mean objectives, is targeted by means of a robust Gaussian process, an acquisition based on the expected hypervolume improvement (EHVI) and an active-learning step. In bounding-box approaches, the vector of per-objective risk measures of each design is placed in a box, which is built either from error bounds of three standard deviations \citep{rivier2022sabba} or from a credible band \citep{inatsu2024bounding}. Only those designs whose boxes are not dominated are refined, so that dominance is decided between boxes and without recourse to the hypervolume, and the high-probability guarantee of \citet{inatsu2024bounding} bounds the distance to the front of the risk vectors. ERGO and its successor ERGO-II \citep{wauters2022ergo,wauters2024ergoii} assume the input noise to be Gaussian and obtain the mean and the variance of each objective from a Taylor expansion of the posterior mean, both of which are then minimized, either with a Euclidean expected improvement or with the EHVI of the front of means and variances. It should be noted that in all of these methods the robust summary is computed for each design separately, and hence nothing is said about a joint realization. Nor do two moments per design say anything about a tail, and under the value-at-risk a vector of per-objective quantiles need not be attained by any single realization (Section~\ref{sec:realizability}).

\paragraph{Risk along scalarization directions.} As was observed by \citet{fliege2014robust}, robustification and scalarization do not commute in general. In \citet{tu2025scalarisation}, the risk is taken either per design or per direction of a realized front, and both of these orders are related to the path-wise one in Section~\ref{sec:radial}. In one of their examples, a surrogate is fitted over the joint space of designs and parameters, and points are selected by a hypervolume improvement with an upper confidence bound, the target being the hypervolume of the conditional value-at-risk of the exit distance, taken per design and per direction.

\paragraph{Random fronts and joint realizations.} Random Pareto fronts were generated already by \citet{binois2015quantifying}, by conditional simulations of a Gaussian-process posterior, and summarized through the Vorob'ev expectation of their attainment function. Their uncertainty, however, is that of the surrogate, which shrinks as evaluations accumulate, and neither a perturbation law nor a risk level nor a robust summary of a design is involved. In \citet{trappler2025conditional}, the Pareto front and set are treated as random objects under an environmental variable that is shared by all designs. Each realization of the variable induces a conditional front, and the risk object is the probability of being Pareto-optimal on it. In concurrent work, \citet{trappler2026expected} maximizes the expected hypervolume of a set of designs under one shared draw, a target which is the risk-neutral member of the family of Section~\ref{sec:measure} under a common shock. In both of these methods the simulator is run at known values of the variable, whereas in our setting only nominal designs are evaluated. As can be seen from Table~\ref{tab:related}, these two are the only methods that aggregate the hypervolume per realization, and they do so in expectation only, not with a tail risk.

\paragraph{Adjacent lines.} Our acquisition builds computationally on the noisy expected hypervolume improvement (NEHVI) and its logarithmic form \citep{daulton2021parallel,ament2023}. Kriging-based multi-objective simulation optimization \citep{rojasgonzalez2020multiobjective} and bi-objective ranking and selection \citep{rojasgonzalez2025biobjective} pursue the same goal under output noise, and like these acquisitions they are risk-neutral. Without surrogates, robust multi-objective programming replaces the law by an uncertainty set and studies min--max and set-based notions of efficiency \citep{ehrgott2014minmax,bokrantz2017necessary,botte2019dominance}. In the set-valued min--max concepts the worst case is attained on the uncertainty set by construction. A worst-case vector taken objective by objective, which is the summary of worst-case NEHVI in this study, is in general attained by no single scenario, so the question of realizability arises there as well. Adversarially and distributionally robust Bayesian optimization are for the most part single-objective \citep{bogunovic2018adversarial,kirschner2020distributionally}, and so is the Bayesian optimization of the value-at-risk and the conditional value-at-risk \citep{cakmak2020bayesian}. Evolutionary robust optimization averages over sampled perturbations during the search, also with several objectives \citep{deb2006introducing}, and needs many evaluations of each design.

\section{Problem setting and preliminaries}
\label{sec:setting}

Let $\X=[0,1]^d$, and let $f:\X\to\R^M$ be an expensive black-box function whose objectives are all to be maximized. If a design $x$ is chosen, the design that is actually implemented is $T(x,\xi)$, where $\xi\sim P_\xi$ on $\XiSet\subseteq\R^d$. The \emph{outcome} of $x$ is denoted by $y_x(\xi)=f(T(x,\xi))$, and its set of attainable outcomes by $g_x(\XiSet)=\{y_x(\xi):\xi\in\XiSet\}$. As in \citet{daulton2022mars}, $f$ is evaluated at nominal designs, so that the noise only enters at the implementation. A reference point $\refpoint\in\R^M$ is fixed throughout the paper. For a finite set $F$, the hypervolume indicator $\HV(F;\refpoint)$ is the Lebesgue measure of the set $\{z:\refpoint\prec z\preceq y\text{ for some }y\in F\}$.

\paragraph{Multivariate value-at-risk.} The $\alpha$-level set of $x$ is defined as $\mathcal L_\alpha(x)=\{z\in\R^M:\ P(y_x(\xi)\succeq z)\ge\alpha\}$, which is a lower set, and its multivariate value-at-risk $\MVaR_\alpha(x)$ is the set of non-dominated points of $\mathcal L_\alpha(x)$ \citep{daulton2022mars}. Since both sets dominate the same region, $\HV(\MVaR_\alpha(x))$ is equal to the Lebesgue measure of $\mathcal L_\alpha(x)$ above $\refpoint$, and this region is limited by the boundary $\partial\mathcal L_\alpha(x)$ of the level set, on which there lie, besides the points of $\MVaR_\alpha(x)$, weakly dominated points as well. Because the objectives are maximized, $\mathcal L_\alpha(x)$ is the $\alpha$-superlevel set of the survival function $z\mapsto P(y_x(\xi)\succeq z)$, and $\MVaR_\alpha(x)$ is a survival contour. It corresponds to the multivariate value-at-risk of \citet{prekopa2012}, which is a multivariate quantile built on the distribution function, applied to the losses $-y_x(\xi)$ \citep[for the two constructions, see][]{cousin2013multivariate}. In the following, the word quantile is only used for scalars. \MARS\ evaluates a collection by the hypervolume of the union $\bigcup_i\MVaR_\alpha(x_i)$. For the optimization, it draws one random Chebyshev weight $w$ per iteration, takes the value-at-risk of the scalarized outcome $\min_m w_m(y_{x,m}-\refpoint_m)$ over $n_w$ draws of $\xi$ and applies noisy expected improvement under the posterior. Its normalization of the objectives, which is common to all designs in an iteration \citep[Appendix~G.1]{daulton2022mars}, only rescales $w$, and $w$ will denote the rescaled weight.

\paragraph{Risk functionals.} Since larger values are better, the risk of a scalar $Z$ lies in its lower tail. The value-at-risk of $Z$ is $\VaR^-_\alpha[Z]=\sup\{z:P(Z\ge z)\ge\alpha\}$, and its lower-tail conditional value-at-risk is the average over the worst $1-\alpha$ fraction, $\CVaR^-_\alpha[Z]=(1-\alpha)^{-1}\int_0^{1-\alpha}q_u(Z)\,du$, where $q_u$ denotes the lower $u$-quantile. This form is coherent with or without atoms \citep{rockafellar2002,acerbi2002}, and it is equal to $\E[Z\mid Z\le q_{1-\alpha}(Z)]$ for continuous distributions. When $\alpha$ decreases from $1$ to $0$, the conditional value-at-risk $\CVaR^-_\alpha[Z]$ increases from the essential infimum of $Z$ to the mean $\E[Z]$, which is the risk-neutral end, whereas the quantile $\VaR^-_\alpha[Z]$ and the MVaR set continue to move toward the best outcomes. Therefore, the risk-neutral case is a limit of the CVaR but not of the quantile. In subscripts such as $V_{\CVaR}$, the superscript is omitted.

\begin{assumption}\label{ass:lipschitz}
The map $\xi\mapsto f(T(x,\xi))$ is Lipschitz on $\XiSet$ for every $x$, and outcomes lie in a bounded box above $\refpoint$ (so all hypervolumes are finite and all risk functionals below are well defined).
\end{assumption}
Under feasibility masking, where an infeasible realization is mapped to $\refpoint$, the outcome jumps at the feasibility boundary. In this case, the first part of the assumption holds separately on the feasible and on the infeasible part of $\XiSet$, which is all that is used in Theorem~\ref{thm:support}.

\section{Realizability of MVaR thresholds}
\label{sec:realizability}

Let $\dimH$ denote the Hausdorff dimension and $\Hm$ the $(M-1)$-dimensional Hausdorff measure \citep{falconer2003}, and let $r=\dimH\XiSet$ be the dimension of the support of the noise. A scalar effective noise, i.e., a perturbation $t\,v$ along a fixed direction $v\in\R^d$ with a random scalar $t$, or more generally one along a smooth curve in $\R^d$, has $r=1$, whereas an isotropic Gaussian perturbation, which can take any value in $\R^d$, has $r=d$.

\begin{theorem}[Support dimension]\label{thm:support}
Under Assumption~\ref{ass:lipschitz}, the inequality $\dimH g_x(\XiSet)\le r$ holds for every $x$, whereas $\partial\mathcal L_\alpha(x)$ is the graph of a Lipschitz function on a hyperplane and has dimension $M-1$, and its part above $\refpoint$ has a positive $\Hm$-measure if $\HV(\MVaR_\alpha(x))>0$. As a consequence, if $r<M-1$, we have $\Hm\big(g_x(\XiSet)\cap\partial\mathcal L_\alpha(x)\big)=0$, which means that $\Hm$-almost every point of $\partial\mathcal L_\alpha(x)$ is not an attainable outcome of $x$.
\end{theorem}

\begin{theorem}[Non-realizability at almost every level, $r=M-1$]\label{thm:generic}
Let $\XiSet$ be the closure of an open subset $\XiSet^\circ$ of a $C^{M-1}$ manifold of dimension $M-1$ with $\Hm\big(y_x(\XiSet\setminus\XiSet^\circ)\big)=0$, let every marginal outcome $y_{x,m}(\xi)$ have an atomless law, and let the dominance probability $h(\xi)=P\big(y_x(\xi')\succeq y_x(\xi)\big)$, $\xi'\sim P_\xi$ independent of $\xi$, be of class $C^{M-1}$ on $\XiSet^\circ$. Then for Lebesgue-almost every $\alpha\in(0,1)$, $\Hm\big(g_x(\XiSet)\cap\partial\mathcal L_\alpha(x)\big)=0$. In particular, for bi-objective problems with scalar-effective noise and a $C^1$ dominance probability, the noise values in $\XiSet^\circ$ at which a point of $\partial\mathcal L_\alpha(x)$, and with it an MVaR threshold, is attained are isolated at almost every level.
\end{theorem}
Both theorems refer to the boundary of the level set and not to the MVaR set, because the region that is measured by $\HV(\MVaR_\alpha(x))$ is limited by this boundary. The MVaR set consists of the non-dominated points of the boundary, and its dimension can be smaller. For example, in the case of scalar noise and three objectives, the MVaR set can be a curve, and it is possible that no point of this curve is an outcome. To see this, let $t$ be uniform on $[0,1]$ and $Y=(t,\,1-t,\,\sin\pi t)$, so that $M=3$ and $r=1$. For a given $z$, the values of $t$ with $Y\succeq z$ form an interval, and the probability of the event $\{Y\succeq z\}$ is the length of this interval. If $z$ is a non-dominated point of the level set, the interval has the length $\alpha$, and each coordinate of $z$ is active at one of its two ends. For an interval that starts at $t=a$, this gives the point $(a,\,1-a-\alpha,\,\sin(\pi\min\{a,1-a-\alpha\}))$, and the MVaR set is the curve that consists of these points for $0\le a\le1-\alpha$. None of these points is an outcome, because the first two coordinates of an outcome add up to one, whereas those of a point on the curve add up to $1-\alpha$. In the following, MVaR thresholds are called unattainable if $\Hm$-almost all points of the boundary are not outcomes.

\begin{proposition}[One design: the MVaR hypervolume is not an $\alpha$-quantile]\label{prop:single}
Let $x$ be a design with outcome $Y=f(T(x,\xi))$, and denote by $\bar z\in\R^M$ the vector of its marginal lower quantiles, whose coordinates are $\bar z_m=\sup\{z_m:\ z\in\MVaR_\alpha(x)\}=\VaR^-_\alpha[Y_m]$. Then $Y\succeq z$ for all $z\in\MVaR_\alpha(x)$ if and only if $Y\succeq\bar z$. Also, $P(Y\succeq\bar z)<\alpha$ unless $\MVaR_\alpha(x)=\{\bar z\}$. Hence, with the same exception and whatever the dimension $r$ of the noise, the probability that the realized outcome of the design dominates the region $\bigcup_{z\in\MVaR_\alpha(x)}\{y:\ y\preceq z\}$, whose Lebesgue measure above the reference point is $\HV(\MVaR_\alpha(x))$, is less than $\alpha$ (proof in Appendix~\ref{app:proof-realizability}).
\end{proposition}

Each threshold of an MVaR set is a statement about one event of probability $\alpha$, and these events are different for different thresholds. The hypervolume of the set is therefore the volume of a region that the design realizes jointly with a probability below $\alpha$, and the less comonotone the objectives are under the noise, the further below $\alpha$ this probability is. We refer to this as the per-design pooling defect, and the union adds a cross-design defect to it.

\begin{proposition}[The union score against the realized front]\label{prop:union}
Let $X$ be any collection. (i) The union $\bigcup_i\MVaR_\alpha(x_i)$ has the hypervolume $U_{\VaR}(X)$ of Theorem~\ref{thm:commutation}. (ii) This hypervolume is at most as large as the direction-wise certificate $Q_{\VaR}(X)$ of the collection. (iii) It \emph{cannot} be compared with the realized-front value $J_{\CVaR}(X)$ in general, because there are collections for which it is larger than this value and others for which it is smaller.
\end{proposition}
Appendix~\ref{app:proof-realizability} contains the proofs of both theorems and of Proposition~\ref{prop:union}. The reason why the union score can overstate as well as understate the realized-front value $J_{\CVaR}(X)$ is a structural one, and it is identified in Section~\ref{sec:radial}. Theorem~\ref{thm:support} does not imply that MVaR is uninformative. MVaR is a valid family of probabilistic certificates, and for a discrete outcome law, whose MVaR set is finite, the theorem does not say anything. What the theorem does say is that the hypervolume of MVaR is not the hypervolume of anything that happens. The measure that is proposed in the next section is correct in all of these cases.

\paragraph{Scope of the theorems.} With full-dimensional Gaussian implementation noise we have $r=d$, and the obstruction applies when $d<M$, always for $d<M-1$ (Theorem~\ref{thm:support}) and for almost every risk level when $d=M-1$ (Theorem~\ref{thm:generic}). In the suite of Section~\ref{sec:experiments}, this is the case for ToyRobust and for the three- and four-objective Gaussian-mixture (GMM) problems. The theorems are statements about this regime, which is common in practice, for example in the case of a single tolerance, a rank-deficient covariance or one shared drift. It should be noted that jointness, coherence and the commutation theorem of Section~\ref{sec:radial} do not depend on $r$.

\section{The realized-front measure}
\label{sec:measure}

\begin{definition}[Realized-front hypervolume and robust value]\label{def:rhv}
For a finite collection $X=\{x_1,\dots,x_n\}$ and independent $\xi_1,\dots,\xi_n\sim P_\xi$, let
\begin{equation}
  \RHV(X;\xi)\ =\ \HV\big(\{f(T(x_i,\xi_i))\}_{i=1}^n;\ \refpoint\big),
  \qquad \xi=(\xi_1,\dots,\xi_n).
  \label{eq:rhv}
\end{equation}
For a given law-invariant risk functional $\rho$, the robust value of the collection is defined as $V_\rho(X)=\rho[\RHV(X;\xi)]$. As our main choice we use $\rho=\CVaR^{-}_\alpha$, i.e., the lower-tail conditional value-at-risk of Section~\ref{sec:setting}, at the same level $\alpha$ as the MVaR that it replaces. In addition, the quantile $\rho=\VaR^-_\alpha$ is reported, since it is the direct analog of the promise of MVaR that the realized front has a hypervolume of at least $v$ with probability $\alpha$. In the risk-neutral limit, the CVaR becomes the expectation $\rho=\E$, which is called the path-averaged robust hypervolume in the following.
\end{definition}

It should be noted that the expectation $V_\E$ penalizes fragile designs as well, but since in an average the bad builds can be made up for by good ones, and since $V_\E$ does not depend on $\alpha$, it cannot support a robustness claim at level $\alpha$ on its own. Nevertheless, it is kept in the paper, because the submodularity of Lemma~\ref{lem:structure} and the guarantees of Section~\ref{sec:pshi} hold for $V_\E$, whereas they do not hold for the tail functionals (Theorem~\ref{thm:noratio}).

In this definition, the risk functional $\rho$ is applied to a scalar. The hypervolume of a realized front is just a number, and the only thing that is needed is an ordinary lower-tail CVaR of this number. The argument of Section~\ref{sec:realizability} relies on three properties of the measure, which can be described as follows. Every objective vector that enters \eqref{eq:rhv} is an attained outcome, so that the measure stays on the support whose dimension is bounded in Theorem~\ref{thm:support}. This property is called \emph{realizability} in the following. The outcomes that are scored together come from the same realization of the implementation noise, and we call this property \emph{jointness}, since it is exactly what is violated by the union rule. Finally, \emph{coherence} is obtained because $\CVaR^-_\alpha$ is a coherent risk measure of a scalar and decision-relevant quantity \citep{artzner1999,rockafellar2000}. It is not necessary to use a survival contour or a multivariate quantile. What the measure certifies is that, over the worst $(1-\alpha)$ fraction of the implementations, the hypervolume of the front is $V$ on average, and this is a statement about something that happens.

\paragraph{Noise coupling.} In Definition~\ref{def:rhv}, the perturbations of the different designs are drawn independently, as would be the case for designs that are built separately (e.g., on different machines). An alternative to this is a \emph{common shock}, where one draw of $\xi$ is applied to all designs of a build (e.g., when they are made in one run of the same machine, or operated under the same ambient conditions). For a Gaussian law with mean zero, there is also an intermediate case, which is the shared-factor model of \citet{vasicek2002}. In this model, $\xi_i=\sqrt{\lambda}\,\eta+\sqrt{1-\lambda}\,\varepsilon_i$, where $\eta$ is drawn once per build and $\varepsilon_i$ once per design. Each $\xi_i$ still follows the given law, but a share $\lambda$ of the noise variance is now common to all designs of the build. With $\lambda=0$ we obtain the independent draws and with $\lambda=1$ the common shock. The coupling is important because it determines how often the designs fail at the same time. If the draws are independent, it seldom happens that all designs of a collection have a bad draw in the same build, and the collection receives credit for this, which is a form of hedging. With a common shock it does not receive this credit. We therefore regard independence as the optimistic case and assess the robust claim under the common shock. It is possible, however, to construct collections for which the opposite is true. Take, for example, two designs of which one is good exactly when a scalar shock is positive and the other exactly when it is negative. If the law of the shock is continuous and symmetric, a common shock leads to a good design in every build, whereas with independent draws both designs are bad in one quarter of the builds. All collections in the experiments were scored under both couplings and, on the problems with a Gaussian law, also with $\lambda=1/2$.

\paragraph{Whose risk.} The measure at the level of the collection describes the risk of a decision maker for whom the designs of the front are built together, for example in the case of a product line, an ensemble or a batch of experiments. A decision maker who only selects one design $x$ will be faced with only one implementation $T(x,\xi)$ at a time. For this case, the same principle can be used for the single design, which delivers the dominated volume of its one realized outcome, $\HV(\{y_x(\xi)\};\refpoint)$, and the expectation or the lower-tail CVaR of this volume is the summary for the design. The hypervolume of the MVaR set of the design is not a quantile of this volume (Proposition~\ref{prop:single}).

The following lemma uses three terms for set functions \citep{krause2014}. A set function is normalized if its value for the empty set is zero, and it is monotone if its value never decreases when a design is added. The increase $V_\rho(X\cup\{x\})-V_\rho(X)$ is called the marginal gain of the design $x$. The function is submodular if this gain never increases when designs are added to $X$.

\begin{lemma}[Structure]\label{lem:structure}
On any finite ground set: (i) $X\mapsto\RHV(X;\xi)$ is, for every $\xi$, a normalized monotone submodular set function. (ii) $V_\E$ is normalized, monotone and submodular. (iii) $V_{\CVaR_\alpha}$ and $V_{\VaR_\alpha}$ are normalized and monotone, but not submodular in general.
\end{lemma}
\begin{proof}
(i) The hypervolume of a point set is a coverage function and hence monotone submodular \citep{krause2014}, and adding a design adds one point to the set. (ii) A nonnegative mixture of submodular functions is again submodular \citep{krause2014}. (iii) Both functionals are monotone and vanish at zero, so that the first claim follows from (i). A coverage function whose CVaR is not submodular is given by \citet{wilder2018}. For both functionals it can also be seen from the instance of Theorem~\ref{thm:noratio}, in which two designs have the value zero on their own but a positive value together.
\end{proof}

\section{The scalarization representation}
\label{sec:scalarization}

For a direction $w$ on the positive orthant of the unit sphere $\mathbb{S}^{M-1}_+$ define the hypervolume scalarization
\begin{equation}
  s_w(y)\ =\ \min_{m}\ \pos*{\frac{y_m-\refpoint_m}{w_m}},
  \qquad
  \cM\ =\ \frac{\pi^{M/2}}{2^M\,\Gamma(M/2+1)} ,
  \label{eq:scal}
\end{equation}
where $\cM$ denotes the volume of the positive orthant of the unit ball. It was shown by \citet{deng2019approximating} and \citet{zhang2020random} that $\HV(F;\refpoint)=\cM\,\E_{w}[\max_{y\in F}s_w(y)^M]$ for any finite $F$, with $w$ uniform on $\mathbb{S}^{M-1}_+$. This holds because the ray from $\refpoint$ in direction $w$ leaves the dominated region at the distance $\max_y s_w(y)$, so that the volume is obtained by integrating the $M$-th power of this distance over the directions.

\paragraph{Computing hypervolume.} The identity also provides a randomized estimator of the hypervolume. In this paper it is only used to estimate hypervolumes, and never to compute them exactly.

\begin{theorem}[Realized-front value as a scalar expectation]\label{thm:identity}
Under Assumption~\ref{ass:lipschitz}, for every finite $X$,
\begin{equation}
  V_\E(X)\ =\ \cM\ \E_{w}\,\E_{\xi}\Big[\ \underbrace{\max_{i}\ s_w\big(y_{x_i}(\xi_i)\big)^M}_{=:\,S_w(X;\xi)}\ \Big],
  \label{eq:identity}
\end{equation}
where $S_w(X;\xi)$ denotes the largest of the scalarized \emph{realized} outcomes. (We write the scalarization of a single point in lower case, $s_w(y)$, and use upper case for its maximum $S_w(X;\xi)$ over the realized outcomes of a collection, which is a random variable.)
\end{theorem}
\begin{proof}
Apply the identity pointwise in $\xi$ to the realized front. By Assumption~\ref{ass:lipschitz} the integrand is bounded, so that the order of the two expectations can be changed (Fubini's theorem, see \citealp{evans2015measure}).
\end{proof}

\begin{proposition}[Greedy marginal gain]\label{prop:gain}
For $x\notin X$ and $\xi_c\sim P_\xi$ independent of $\xi$,
\begin{equation}
  V_\E(X\cup\{x\})-V_\E(X)\ =\ \cM\ \E_{w}\,\E_{\xi,\xi_c}\Big[\pos*{\,s_w\big(y_x(\xi_c)\big)^M-S_w(X;\xi)\,}\Big].
  \label{eq:gain}
\end{equation}
\end{proposition}

From Equation~\eqref{eq:gain} it can be seen that, for the correct measure, the greedy step is a \emph{one-dimensional expected improvement}, in which the scalar $s_w(y_x)^M$ is compared with a random incumbent $S_w(X;\xi)$. Acquisitions of this type are already optimized by scalarized methods such as ParEGO \citep{knowles2006parego} and \MARS, and they can be handled well by gradient methods. What is new is that, with the correct direction law and the power $M$, the expectation of the acquisition is exactly equal to the hypervolume gain, where the directions have to be uniform on the positive part of the unit sphere and not on the simplex. Proposition~\ref{prop:gain} is proved in Appendix~\ref{app:proof-scalarization}.

Within this family, the acquisition of \MARS, as defined by \citet{daulton2022mars}, is the noisy expected improvement of the value-at-risk of one Chebyshev scalarization. With this proposition, a question can be answered that was raised by the first campaigns, namely how a method with a single random scalarization per iteration can perform better than hypervolume-based methods on a hypervolume measure. The acquisition of \MARS\ is path-consistent and easy to optimize, and the quantity that it optimizes is a legitimate robustness measure. This measure, however, is homogeneous of degree one in $y-\refpoint$, whereas the hypervolume has degree $M$, and it is marginal in $w$, so that it is not the hypervolume of anything. It is also reported by a rule that gives credit to points that cannot be realized. \PSHI\ keeps this mechanism and can be obtained from \MARS\ by replacing the Chebyshev weights with hypervolume directions of degree $M$, the survival contours of the single designs with the realized joint front, and a marginal VaR with an expectation or a lower-tail CVaR.

\section{Radial representation of the measures}
\label{sec:radial}

By means of the scalarization identity, the hypervolume-based scores of this literature and the proposed measure can be given a unified representation, in which it can be seen at which step realizability is lost. Theorem~\ref{thm:radial} restates forms that are already known, in our notation \citetext{\citealp[Theorem~5.1]{daulton2022mars}; \citealp[Example~3.5, Proposition~5.1]{tu2025scalarisation}; \citealp[Equation~(20)]{tu2024random}}, and risks along rays have also been studied by \citet{prekopa2018risk} under the name of risk tomography. In the following, $S^{(i)}_w=s_w(y_{x_i}(\xi_i))^M$ denotes the scalarized realized outcome of design $i$ in direction $w$. The proofs of this section can be found in Appendix~\ref{app:proof-radial}.

\begin{theorem}[Radial representation of MVaR]\label{thm:radial}
The level set $\mathcal L_\alpha(x)$, whose non-dominated points form $\MVaR_\alpha(x)$, is a lower set whose radial function from $\refpoint$ in direction $w$ is the quantile $\VaR^-_\alpha[s_w(y_x(\xi))]=\sup\{t:P(s_w(y_x)\ge t)\ge\alpha\}$. Hence
\begin{equation}
  \HV\big(\MVaR_\alpha(x)\big)=\cM\,\E_w\big[\VaR^-_\alpha[S^{(x)}_w]\big],
  \qquad
  \HV\Big(\bigcup_i\MVaR_\alpha(x_i)\Big)=\cM\,\E_w\Big[\max_i\VaR^-_\alpha[S^{(i)}_w]\Big].
  \label{eq:radial}
\end{equation}
\end{theorem}

The same construction applies to the realized front of a collection. Its level set $\mathcal M_\alpha(X)=\{z:\ P(\text{some realized outcome of }X\text{ dominates }z)\ge\alpha\}$ has a radial function $t_w$ with $t_w^M=\VaR^-_\alpha[\max_iS^{(i)}_w]$, so that its hypervolume is $Q_{\VaR}(X)$ of Theorem~\ref{thm:commutation} below. This set is the $\alpha$-superlevel set of the attainment function of the realized front, i.e., a survival contour of the random front, and each of its boundary points is dominated by a realized outcome without being, in general, an outcome itself.

With these results, it is possible to explain what it means to apply MVaR jointly. If MVaR is applied one design at a time, the result is the union-MVaR score $U_{\VaR}(X)$ of \eqref{eq:radial}. If, on the other hand, the survival contour of the realized front of the \emph{collection} is used, the result is the set $\mathcal M_\alpha(X)$, which contains the union of the per-design sets, and therefore $Q_{\VaR}$ is never below the score of \MARS. However, since this measure is built on a quantile, it is not coherent, and it inherits the non-realizability of MVaR. The measure that is realizable is $J$.

\begin{theorem}[Commutation]\label{thm:commutation}
For a law-invariant risk functional $\rho$ over the noise, define
\begin{align*}
  U_\rho(X)&=\cM\,\E_w\Big[\max_i\rho_\xi\big[S^{(i)}_w\big]\Big] &&\text{(union of marginal certificates, with $U_{\VaR}$ as in \eqref{eq:radial})},\\
  Q_\rho(X)&=\cM\,\E_w\Big[\rho_\xi\big[\max_i S^{(i)}_w\big]\Big] &&\text{(direction-wise joint certificate)},\\
  J_\rho(X)&=\rho_\xi\Big[\cM\,\E_w\big[\max_i S^{(i)}_w\big]\Big] &&\text{(the realized-front value $V_\rho$)}.
\end{align*}
(i) If $\rho$ is monotone, then $U_\rho\le Q_\rho$. (ii) If $\rho$ is concave and positively homogeneous, then $Q_\rho\le J_\rho$. (iii) For $\CVaR^-_\alpha$, which has all of these properties, we have $U_{\CVaR}\le Q_{\CVaR}\le J_{\CVaR}$. (iv) If $\rho$ is monotone, the gap $Q_\rho-U_\rho$ is zero whenever there is one design which dominates all others in every direction with probability one. (v) For $\CVaR^-_\alpha$ and $\VaR^-_\alpha$, the gap $J_\rho-Q_\rho$ is zero whenever the variables $\max_iS^{(i)}_w$, $w\in\mathbb{S}^{M-1}_+$, are comonotone.
\end{theorem}

Theorem~\ref{thm:commutation} shows that the three measures are built from the same three operations, that is, from the maximum over designs, the average over directions and the risk over the noise, and that they only differ in the order in which these operations are applied. \citet{tu2025scalarisation} take the risk either per design, as in $U_\rho$, or per direction of a front that is realized under one draw, as in $Q_\rho$, and they also give conditions under which the two orders of risk and scalarization lead to the same result. However, the measure $J$, in which the risk is taken last, is not among their indicators. In Theorem~\ref{thm:commutation}, the maximum over designs, the direction average and a coherent risk are ordered, and realizability means that the risk is taken \emph{outside} the direction average. To see this, note that in each direction both $U$ and $Q$ certify a point that is dominated by some realization, but that this realization is in general different for different directions. For this reason, the surface that is described by $U$ and $Q$ is $(M-1)$-dimensional, while the set of its realizers has dimension $r$ (Theorem~\ref{thm:support}). Only $J$ (the letter J stands for joint) certifies something that actually occurs. The difference $Q-U$ can be interpreted as the additional credit that a collection obtains because the designs are implemented independently and therefore rarely fail at the same time, whereas the difference $J-Q$ results from jointness across \emph{directions}. It should also be noted that the measures become more difficult to optimize in the same order. For every monotone $\rho$, the union score $U_\rho$ is, in each direction, the maximum of constants that each depend on one design only, and it is therefore a submodular function of the collection. This is not the case for $Q_\rho$ and $J_\rho$ (Lemma~\ref{lem:structure} and Theorem~\ref{thm:noratio}), which means that the greedy guarantee is lost when jointness and realizability are required.

\section{\PSHI: path-wise scalarized hypervolume improvement}
\label{sec:pshi}

\subsection{Estimator}

Given the data $\mathcal D_t=\{(x_i,f(x_i))\}_{i\le t}$ and a Gaussian-process posterior, the following quantities are drawn once per iteration, namely $S$ posterior sample paths $\tilde f_1,\dots,\tilde f_S$ obtained by pathwise conditioning \citep{wilson2020efficiently}, one perturbation $\xi^{(s)}_i$ per path and evaluated design, one perturbation $\xi^{(s)}_c$ per path for the candidate, and $L$ directions $w_1,\dots,w_L$ that are uniform on $\mathbb{S}^{M-1}_+$. Let
\begin{equation}
  I_{s\ell}=\max_{i\le t}\ s_{w_\ell}\big(\tilde f_s(T(x_i,\xi^{(s)}_i))\big)^M,
  \qquad
  g_{s\ell}(x)=s_{w_\ell}\big(\tilde f_s(T(x,\xi^{(s)}_c))\big)^M .
  \label{eq:TG}
\end{equation}
The hypervolume of the realized front of build $s$ is estimated by the identity on that build alone, i.e., by $H_s=\cM\,\frac1L\sum_\ell I_{s\ell}$, and after the candidate has been added to the build, the estimate becomes $H_s(x)=\cM\,\frac1L\sum_\ell\max(I_{s\ell},g_{s\ell}(x))$. The acquisitions are then given by
\begin{align}
  \PSHI\text{-J}_t(x)&=\rho\big[\{H_s(x)\}_{s}\big]-\rho\big[\{H_s\}_{s}\big],
  \qquad \rho\in\{\CVaR^-_\alpha,\VaR^-_\alpha\},
  \label{eq:pshij}\\
  \PSHIC_t(x)&=\frac{\cM}{L}\sum_{\ell}\Big(\CVaR^-_\alpha\big[\{\max(I_{s\ell},g_{s\ell}(x))\}_{s}\big]-\CVaR^-_\alpha\big[\{I_{s\ell}\}_{s}\big]\Big),
  \label{eq:pshic}\\
  \PSHI\text{-MVaR}_t(x)&=\frac{\cM}{L}\sum_{\ell}\Big(\VaR^-_\alpha\big[\{\max(I_{s\ell},g_{s\ell}(x))\}_{s}\big]-\VaR^-_\alpha\big[\{I_{s\ell}\}_{s}\big]\Big),
  \label{eq:pshim}\\
  \PSHIE_t(x)&=\frac{\cM}{SL}\sum_{s,\ell}\pos*{g_{s\ell}(x)-I_{s\ell}},
  \label{eq:pshie}
\end{align}
where the sample $\CVaR^-_\alpha$ is the mean of the $\lceil(1-\alpha)S\rceil$ smallest values (that is, the CVaR of the empirical measure at the level $1-\lceil(1-\alpha)S\rceil/S$) and the sample $\VaR^-_\alpha$ is the $(\lfloor(1-\alpha)S\rfloor+1)$-th smallest value. It can be seen from these definitions that the four forms use the same two operations, namely the average over directions and the risk over builds, and that they only differ in the order in which these two operations are applied. In \PSHI-J, the average over the directions is computed first, so that every $H_s$ is the hypervolume of a front that has actually occurred, and the risk is taken afterwards. For this reason, \PSHI-J is the greedy step of the realizable measure $J$, and we use it as our main method. In \PSHI-CVaR and \PSHI-MVaR, the order is reversed, which means that the risk is taken in each direction and the average is computed afterwards. The targets of these two forms are the direction-wise certificates $Q_{\CVaR}$ and $Q_{\VaR}$. Both forms can be split into one-dimensional expected improvements, but they also inherit the direction-dependent realizers of Theorem~\ref{thm:commutation}. In the risk-neutral limit, which corresponds to \PSHI-E, the two orders lead to the same result. All four forms have the same computational cost. It should also be noted that none of the four forms uses a dominance probability, either between two realized fronts or between a candidate and an incumbent.

\begin{proposition}[Exact target consistency and cost]\label{prop:consistency}
Conditional on the paths, perturbations and directions, $\PSHI\text{-J}_t(x)$ is the marginal gain of $V_\rho=J_\rho$ itself for $\rho\in\{\CVaR^-_\alpha,\VaR^-_\alpha\}$. $\PSHIC_t(x)$ is the marginal gain of $Q_{\CVaR}$, a certified lower bound on $J_{\CVaR}$ (Theorem~\ref{thm:commutation}). Similarly, $\PSHI\text{-MVaR}_t(x)$ is the marginal gain of $Q_{\VaR}=\HV(\mathcal M_\alpha(X))$ (Section~\ref{sec:radial}), and $\PSHIE_t(x)$ is that of $V_\E$ (Proposition~\ref{prop:gain}). These statements hold for the empirical measure of the draws. In the CVaR forms, the level is then the one at which the sample CVaR is computed. When $S,L\to\infty$, each acquisition converges almost surely to the marginal gain of its target under the joint law of the posterior and the noise (in the case of the quantile forms, provided that the limiting quantile is unique). The cost of building the state is $O(S\,t\,(D+t)+S\,t\,L\,M)$ with $D$ random features, and the cost of evaluating a candidate is $O(S(D+t)+S L M)$. At no point is a hypervolume computed exactly.
\end{proposition}

We now compare this acquisition with those of \citet{daulton2020ehvi,daulton2022mars}. The main practical difference is that only one perturbed input per path and design has to be evaluated, whereas these methods need a joint posterior over $n_w$ perturbed copies of every design. Since the gain is computed on posterior sample paths and cannot be negative, the acquisition explores in a similar way as expected improvement.

\begin{proposition}[Differentiability]\label{prop:diff}
Let $x\mapsto T(x,\xi)$ be locally Lipschitz for every $\xi$ and the sample paths continuously differentiable. Conditional on the draws, each acquisition in \eqref{eq:pshij}--\eqref{eq:pshie} is then locally Lipschitz in the candidate $x$ and therefore differentiable at almost every $x$.
\end{proposition}
\begin{proof}
Each acquisition is a composition of the paths with affine maps, positive parts, minima, maxima, powers, averages and order statistics. All of these are locally Lipschitz, and so is the composition. By Rademacher's theorem \citep{evans2015measure}, it is therefore differentiable at almost every $x$.
\end{proof}

\subsection{Guarantees, and which measure each is about}

As shown in Table~\ref{tab:which}, the four forms have different targets, and different results hold for them. The Hausdorff argument of Section~\ref{sec:realizability} justifies the use of $J$ as the evaluation measure for every form. However, it justifies the acquisition only for \PSHI-J and \PSHI-E, since only their targets are built from quantities that occur.

\begin{table}[t]
\centering\scriptsize
\caption{Overview of the results that have been proved for the different forms of \PSHI, where a dash means that the result has not been proved for that form.}
\label{tab:which}
\begin{tabular}{@{}>{\raggedright\arraybackslash}p{34mm}>{\raggedright\arraybackslash}p{25mm}>{\raggedright\arraybackslash}p{28mm}>{\raggedright\arraybackslash}p{27mm}>{\raggedright\arraybackslash}p{25mm}@{}}
\toprule
 & \PSHI-J & \PSHI-CVaR & \PSHI-MVaR & \PSHI-E \\
\midrule
target & $J_{\CVaR}$ or $J_{\VaR}$, exact & $Q_{\CVaR}\le J_{\CVaR}$, certified bound & $Q_{\VaR}=\HV(\mathcal M_\alpha)$, exact & $V_\E$, exact \\
carries $\alpha$ & yes & yes & yes & no \\
risk taken & over builds, last & per direction & per direction & none \\
every scored value occurs & yes & no, direction-dependent realizers & no, MVaR-type boundary & yes \\
coherent risk & yes (CVaR form) & yes & no (quantile) & yes (trivially) \\
monotone & yes & yes & yes & yes \\
differentiable a.e.\ in $x$ (Prop.~\ref{prop:diff}) & yes & yes & yes & yes \\
submodular, $(1-1/e)$ greedy & no (Thm.~\ref{thm:noratio}) & no (Thm.~\ref{thm:noratio}) & no (Thm.~\ref{thm:noratio}) & yes (Thm.~\ref{thm:guarantee}) \\
approximation of its optimum & $(1-\theta)(1-1/e)$, by \PSHI-E (Thm.~\ref{thm:premium}) & -- & -- & $(1-1/e)$ \\
\bottomrule
\end{tabular}
\end{table}

\begin{theorem}[Stochastic greedy]\label{thm:guarantee}
Let $V=V_\E$ be defined on a finite ground set $\mathcal V$, and assume that $X_N$ is obtained from the initial collection $X_0$ by $N$ greedy steps, in each of which an $\varepsilon$-approximate maximizer of \eqref{eq:gain} under the posterior is chosen, and that the posterior marginal gains differ from the true ones by at most $\delta$, uniformly on $\mathcal V$. If $\mathrm{OPT}_N$ denotes the best value of a subset of size $N$, then
\[
  \E\big[V(X_N)\big]\ \ge\ (1-e^{-1})\,\mathrm{OPT}_N-N(\varepsilon+2\delta).
\]
The Monte Carlo error of \eqref{eq:pshie} satisfies $\mathrm{Var}[\PSHIE_t(x)]\le \cM^2 B^{2M}(1/S+1/L)$, where $B$ is a bound on the scalarized outcomes, so $\varepsilon=O(\cM B^M(S^{-1/2}+L^{-1/2}))$ with high probability.
\end{theorem}

In this bound, three different sources of loss can be seen. The first one is the surrogate, whose error enters through $\delta$. The estimator and the optimizer are the second one, and their errors enter through $\varepsilon$. The third one is myopia, which causes the factor $1-e^{-1}$. The theorem extends the greedy bound of \citet{nemhauser1978}, and it is proved in Appendix~\ref{app:proof-pshi}.

\begin{theorem}[No greedy ratio for the risk-averse forms]\label{thm:noratio}
Fix $\alpha\in(0,1)$, $p\in(1-\sqrt{1-\alpha},\alpha)$ and $\eta\in(0,p)$. Then there exists an instance of the setting of Section~\ref{sec:setting}, with three designs and $N=2$, on which the greedy algorithm with exact values of $J_\rho$, for $\rho\in\{\CVaR^-_\alpha,\VaR^-_\alpha\}$, returns a collection $X_2$ with $J_\rho(X_2)=\eta$, whereas $\max_{|S|\le2}J_{\CVaR}(S)\ge1-(1-p)^2/(1-\alpha)$ and $\max_{|S|\le2}J_{\VaR}(S)=1$. On the same instance $J_\rho(\{x_1\})=J_\rho(\{x_2\})=0<J_\rho(\{x_1,x_2\})$.
\end{theorem}
It is important to note that the lack of a greedy guarantee for \PSHI-J, \PSHI-CVaR and \PSHI-MVaR in Table~\ref{tab:which} is due to their targets, and it can therefore not be removed by a better proof. The instance used in Theorem~\ref{thm:noratio} is obtained by adding a decoy to the two-design example in the proof of Proposition~\ref{prop:union} (Appendix~\ref{app:proof-realizability}). In this instance, each of the first two designs fails more often than $1-\alpha$, but the two designs almost never fail at the same time, whereas a third design always gives a small value. Since a functional of the worst builds does not assign any value to one of the first two designs on its own, and since a sequential acquisition judges each addition by its own gain, the decoy is picked first, after which neither of the other two designs adds anything. In contrast to this, greedy selection on $V_\E$ returns $\{x_1,x_2\}$, which is the optimum of all three functionals. This problem is not specific to greedy selection, since it is known that the conditional value-at-risk of a general monotone submodular function admits no polynomial-time multiplicative approximation \citep{maehara2015}. What can still be guaranteed is given in Theorem~\ref{thm:premium}.

\begin{theorem}[Risk-neutral greedy against the risk-averse optimum]\label{thm:premium}
For a collection $X$ with $V_\E(X)>0$ let $\theta(X)=1-J_{\CVaR}(X)/V_\E(X)\in[0,1]$ be its risk premium, and let $X^\E_N$ be the collection returned by the greedy algorithm of Theorem~\ref{thm:guarantee} for $V_\E$. Then $J_{\VaR}(X^\E_N)\ge J_{\CVaR}(X^\E_N)=\big(1-\theta(X^\E_N)\big)V_\E(X^\E_N)$, and
\[
\E\big[V_\E(X^\E_N)\big]\ \ge\ (1-e^{-1})\max_{|S|\le N}J_{\CVaR}(S)-N(\varepsilon+2\delta),
\]
and the same bound with $(1-e^{-1})\,\alpha\max_{|S|\le N}J_{\VaR}(S)$ in place of its first term.
\end{theorem}
From this result it follows that \PSHI-E is a $(1-\theta)(1-e^{-1})$-approximation to the risk-averse optimum, where $\theta$ is the risk premium of the collection that it returns, which is a quantity that can be observed (Section~\ref{sec:experiments}). It should also be noted that the guarantee is empty when $\theta=1$, i.e., when the lower tail only consists of failures, which is exactly the case in which risk aversion matters most. Both proofs are given in Appendix~\ref{app:proof-pshi}. In addition to the four forms, we consider two forms of \PSHI-J in which the perturbations $\xi^{(s)}_1,\dots,\xi^{(s)}_t,\xi^{(s)}_c$ of a sample path are not independent of each other. In \PSHIJcs, they are all equal, so that the target is the value of $J$ under the common shock of Section~\ref{sec:measure}. In \PSHI-F, they are drawn from the shared-factor model with a fixed value of $\lambda$, and the target is the value of $J$ under this model. \PSHI-J and \PSHIJcs\ are the special cases $\lambda=0$ and $\lambda=1$ of this form. The cost per step is the same in all cases.

\subsection{Algorithm and defaults}

Each iteration of \PSHI\ consists of four steps (Algorithm~\ref{alg:pshi-main}).

\begin{algorithm}[t]
\caption{\PSHI\ (one iteration)}\label{alg:pshi-main}
\begin{algorithmic}[1]
\State fit independent GPs to $\mathcal D_t$ and draw $S$ sample paths, $\{\xi^{(s)}_i\}$, $\{\xi^{(s)}_c\}$, $\{w_\ell\}$
\State compute $I_{s\ell}$ by \eqref{eq:TG} \Comment{$S\,t$ path evaluations}
\State $x_{t+1}\in\arg\max_x \PSHI\text{-J}_t(x)$, or another form \Comment{exact gradients, multi-start L-BFGS}
\State evaluate $f(x_{t+1})$ and set $\mathcal D_{t+1}=\mathcal D_t\cup\{(x_{t+1},f(x_{t+1}))\}$
\end{algorithmic}
\end{algorithm}

The default values are $S=256$ paths, $L=64$ directions, $\alpha=0.9$ and $D=1024$ random features (the default of the path sampler), together with the exact positive part, without smoothing, and a grid with local refinement for $d\le2$, while multi-start L-BFGS (the limited-memory Broyden--Fletcher--Goldfarb--Shanno method, \citealp{liu1989limited}) is used otherwise. If more than one design is to be evaluated per iteration, the designs of the batch are chosen one after the other. A design that has been chosen but not yet evaluated is then treated in \eqref{eq:TG} like the evaluated designs, on the same sample paths.

\section{Experiments}
The estimator was checked before the benchmark was run. For this purpose, we used ToyRobust, where the exact one-step gain of any candidate can be computed, and this check showed that the campaign below measures the method and not its estimator. There was also a pilot study, for which a decision rule had been fixed in advance. As a result of this study, we use the sample-path estimator and not a quadrature variant of it. The runs of the pilot study are not used anywhere below.
\label{sec:experiments}

\paragraph{Protocol.} For all methods one and the same framework, built on BoTorch \citep{balandat2020botorch}, was used, so that their initial designs, surrogate fitting, acquisition optimizer and evaluation code did not differ. The test suite consists of $30$ benchmark functions in $54$ configurations (Table~\ref{tab:problems}), which were run in three campaigns with the same seeds and initial designs, each configuration for $50$ iterations on $20$ seeds. As the main metric, $J_{\CVaR}$ was computed from exact outcomes at the level $\alpha$ of each problem, and for the same final collections $J_{\VaR}$, $Q_{\VaR}$, the risk-neutral $V_\E$ and the union-MVaR hypervolume of \citet{daulton2022mars} were computed as well. The comparisons are paired by seed, and two-sided Wilcoxon signed-rank tests with the Holm adjustment at the $5\%$ level are used \citep{demsar2006statistical}. \MARS, the NEHVI variants and sParEGO \citep{duro2019sparego} cannot weight by feasibility, and on a constrained problem they were therefore compared with the other methods on its masking variant, which is why $54$ distinct problems are compared, $45$ of them with \MARS. A few pairs of a method and a problem were excluded by two rules on the budget, which are the same for all methods. The first rule is a time limit. A method was only run on a problem if one acquisition step at the final size of the design took no more than $30$ minutes on four cores. This was not the case for the path-wise EHVI on CarSideImpact, and hence neither this method nor its common-shock form, which has the same cost, was run on this problem. The second rule is a limit of about $32$\,GB of memory per seed, which corresponds to four cores of the cluster. This limit was exceeded by the MVaR form of NEHVI \citep{daulton2022mars} on every problem on which it was started, and we therefore use its form with a single posterior draw. No problem was excluded because of its cost.

\paragraph{Problems.} ToyRobust and the GMM problems are taken from \citet{daulton2022mars}, the GMM problems being a variant of the problem studied by \citet{frohlich2020noisy}. Branin--Currin is the pair of functions used by \citet{belakaria2019max}, and its constrained form adds the disk constraint of \citet{gelbart2014bayesian}, as in \citet{daulton2020ehvi}. The problems BNH, SRN, CONSTR and OSY are well-known constrained test problems \citep{deb2001multi}. Of these, BNH has been proposed by \citet{binh1997mobes}, SRN by \citet{srinivas1994multiobjective}, and OSY by \citet{osyczka1995new}. The problem MW7 has been taken from \citet{ma2019evolutionary}. In C2-DTLZ2, the constraint of \citet{jain2014evolutionary} is added to DTLZ2. WeldedBeam is due to \citet{ray2002swarm}, and for DiscBrake, VehicleSafety and CarSideImpact we use the forms of \citet{tanabe2020easy}. Finally, the DTLZ problems are those introduced by \citet{deb2005scalable}, the problems ZDT1--3 have been taken from \citet{zitzler2000comparison}, the problems DH1--DH4 from \citet{deb2005searching}, and Penicillin from \citet{liang2021scalable}. All problems are run in the implementation of BoTorch, which deviates from the cited source in a few details.

\begin{table}[tbp]
\centering\scriptsize
\caption{The benchmark suite, with the number $M$ of objectives, the number $d$ of inputs, the number $C$ of constraints and the risk level $\alpha$ of the measure. Unless a law is named, the perturbations are normal, with the standard deviation $\sigma$ of each coordinate given in the units of the problem (the vectors are contained in the configuration files). The abbreviation corr.\ denotes $\mathcal N(0, 0.001\,\Sigma_0)$ with $\Sigma_0=[2.5,-2;-2,2.5]$, and het.\ denotes heteroscedastic noise with $\sigma=0.2\,x$. By mul.\ we mean multiplicative noise $x\odot\xi$ with $\xi\sim\mathcal N(1,0.07^2)$, by sig.\ heteroscedastic noise with a sigmoid gate, and by unif.\ uniform noise. Where several problems or configurations share a row, their entries are separated by slashes, and ``$+$soft'' indicates the second run of a constrained problem, which uses feasibility weighting.}
\label{tab:problems}
\setlength{\tabcolsep}{4.6pt}
\begin{tabular}{@{}lccclll@{}}
\toprule
problem & $M$ & $d$ & $C$ & $\alpha$ & noise & configurations \\
\midrule
ToyRobust & 2 & 1 & 0 & 0.9 & $\sigma=0.1$ & 1 \\
GMM$_2$ & 2 & 2 & 0 & 0.9 (het.\ 0.8) & $\sigma\in\{0.05,0.1,0.2\}$, corr., het., mul. & 6 \\
GMM$_3$ & 3 & 2 & 0 & 0.9, 0.8, 0.7 & $\sigma=0.05$ & 3 \\
GMM$_4$ & 4 & 2 & 0 & 0.9, 0.8 & $\sigma=0.05$ & 2 \\
Branin--Currin & 2 & 2 & 0 & 0.9 & $\sigma=0.05$ & 1 \\
constrained Branin--Currin & 2 & 2 & 1 & 0.7 & $\sigma=0.05$/sig. & 2 $+$soft \\
BNH/SRN/CONSTR & 2 & 2 & 2 & 0.9 & $\sigma=(0.25,0.15)$/$2$/$(0.495,0.25)$ & 3 $+$soft \\
OSY/MW7/C2-DTLZ2 & 2 & 6 & 6/2/1 & 0.9 & vector/$\sigma=0.05$/$\sigma=0.05$ & 3 $+$soft \\
DiscBrake/WeldedBeam & 2 & 4 & 4 & 0.95/0.9 & unif.\ (vector)/vector & 2 $+$soft \\
DTLZ1, 2, 3, 4, 5, 7 & 2/3 & 6/7 & 0 & 0.9 & $\sigma=0.05$ & 12 \\
ZDT1, 2, 3 & 2 & 6 & 0 & 0.9 & $\sigma=0.05$ & 3 \\
DH1--DH4 & 2 & 6 & 0 & 0.9 & vector & 4 \\
Penicillin & 3 & 7 & 0 & 0.8 & vector & 1 \\
VehicleSafety & 3 & 5 & 0 & 0.9 & $\sigma=0.1$ & 1 \\
CarSideImpact & 4 & 7 & 0 & 0.9 & vector & 1 \\
\midrule
total & & & & & & 54 \\
\bottomrule
\end{tabular}
\end{table}

\paragraph{Comparators.} The reference method is the BoTorch implementation of \MARS\ \citep{daulton2022mars}, with the same $\alpha$ and $n_w$, which was also run in its Thompson-sampling and upper-confidence-bound forms \citep{shahriari2015} and in its multi-weight form. Nominal qNEHVI \citep{daulton2021parallel,ament2023} was run both as it is and in its expectation, worst-case and independent-VaR forms. Among the other model-based methods are qParEGO, the batch form of ParEGO \citep{knowles2006parego,daulton2020ehvi}, in which the objectives are scalarized with random Chebyshev weights, and sParEGO, a variant of ParEGO that is meant for uncertain problems, besides ERGO, ERGO-II, RMOBO-IU and the bounding-box method \citep{wauters2022ergo,wauters2024ergoii,qing2023robust,inatsu2024bounding}. The conditional Pareto front method of \citet{trappler2025conditional} also chooses the values of the noise variable, which is not possible in our setting. We therefore only use its integrated EHVI, which is computed on posterior sample paths and is called the path-wise EHVI here. In the first version of this method, every design has its own draw, and in the second version, one draw is shared by all designs (common shock). The shared-draw moment NEHVI is not taken from the literature but was developed for this study. Finally, Sobol search \citep{sobol1967distribution} and three derivative-free optimizers were run, i.e., the non-dominated sorting genetic algorithm II \citep{deb2002fast}, the covariance matrix adaptation evolution strategy \citep{hansen2016cma} and differential evolution \citep{storn1997differential}. Some of the methods are not available in BoTorch and had to be implemented from their descriptions.

\paragraph{Evaluation.} The final collection of each run was evaluated on its exact outcomes. For this purpose, $256$ joint realizations of the perturbations were drawn, first with independent draws and then with a common shock (Section~\ref{sec:measure}). On the $52$ problems with a Gaussian law, this was done a third time with the shared-factor model at $\lambda=1/2$, which is called the factor yardstick in the following. In order to see whether $256$ realizations are sufficient, the evaluation of the eight ablation problems was repeated with $2{,}048$ realizations. As a result, $3$ of the $360$ pairwise orders of the ten main methods changed on the path-wise CVaR and $14$ on the union-MVaR score.

\begin{figure}[tbp]
\centering
\includegraphics[width=\textwidth]{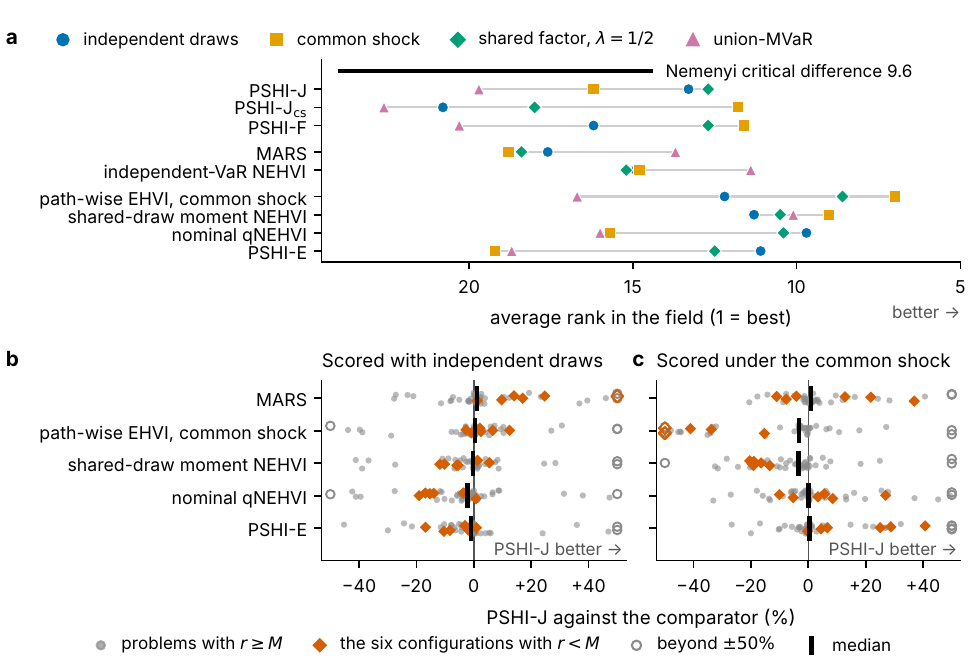}
\caption{Comparison of the main methods. (a) Average ranks of nine methods in the field on the four yardsticks, taken from Table~\ref{tab:ranks}, where rank 1 is the best. The ranks are among $40$ methods, except for \PSHIJcs\ and \PSHI-F, which were each inserted separately and are ranked among $41$ methods. The length of the bar is equal to the Nemenyi critical difference. (b, c) \PSHI-J against five comparators on the path-wise CVaR, with one point for each problem. A point gives the relative difference between the seed means of \PSHI-J and of the comparator, in percent, so that a point to the right of zero is a problem on which \PSHI-J is better. Differences beyond $\pm50\%$ are drawn at the edge as open markers, and a comparator that scores zero where \PSHI-J does not counts as the largest difference. The black tick marks the median. Script \texttt{make\_paper\_figures.py}.}
\label{fig:main}
\end{figure}

\paragraph{Main comparison.} In the three campaigns, $40$ methods were run on $54$ distinct problems, i.e., $38{,}840$ runs of $50$ iterations each, all of which were scored with the same version of the evaluation code (v2.9.8), and hence on the same noise draws. The average ranks of fifteen methods on each yardstick are given in Table~\ref{tab:ranks}, and in Figure~\ref{fig:main} those of nine methods are shown, together with a comparison of \PSHI-J with five comparators problem by problem. The ranks of all $40$ methods, the pairwise comparisons and the other results that are reported here without a table can be recomputed from the per-seed summaries, which are released together with the code and the analysis scripts. The methods are divided into two groups. The first group consists of the risk-averse methods, i.e., \PSHI-J and \MARS\ with their forms, worst-case and independent-VaR NEHVI, and the bounding-box method with its variant, and the robust comparison is made within this group. The methods of the second group optimize an expectation and thus do not give any guarantee for the bad cases (Section~\ref{sec:intro}). They serve as references from stochastic optimization, and besides \PSHI-E, expectation NEHVI and nominal qNEHVI, this group contains the path-wise EHVI in both couplings, RMOBO-IU and its variant, and the shared-draw moment NEHVI. In the following, the results are described in the form of ten findings, which are printed in italics.

\begin{table}[tbp]
\centering\scriptsize
\caption{Average ranks in the field of $40$ methods, where rank 1 is the best. The table contains the ten methods of the second campaign and, of the other methods, the five with the best ranks under the common shock. The ranks are averaged over the $45$ problems on which \MARS\ can be run. Ties are averaged as well, and a problem on which all methods have the score zero is not used for the yardstick in question. The last column gives the median over problems of the mean minutes per run. $J_{\VaR}$ is the realizable quantile of the realized-front hypervolume, while $Q_{\VaR}$ is the hypervolume of the MVaR set of the realized front, which is not realizable (Section~\ref{sec:radial}), and the factor column is based on the shared-factor model at $\lambda=1/2$ on the $44$ problems with a Gaussian law. The Nemenyi critical difference \citep{demsar2006statistical} is $9.6$ ($9.7$ for the factor and union columns), and the best value among the rows shown is printed in bold. \PSHIJcs\ and \PSHI-F were each inserted into the field on their own, so that their ranks are among $41$ methods. Script \texttt{stage3\_tables.py}.}
\label{tab:ranks}
\setlength{\tabcolsep}{3.5pt}
\begin{tabular}{@{}ll rrr rr rr r@{}}
\toprule
 & & \multicolumn{3}{c}{$J_{\CVaR}$} & \multicolumn{2}{c}{quantiles} & & & \\
\cmidrule(lr){3-5}\cmidrule(lr){6-7}
 & method & indep. & common & factor & $J_{\VaR}$ & $Q_{\VaR}$ & union & $V_\E$ & min \\
\midrule
robust & \PSHI-J & 13.3 & 16.2 & 12.7 & 13.8 & 13.8 & 19.7 & 14.3 & 26 \\
 & \PSHI-CVaR & 14.6 & 19.2 & 15.2 & 15.1 & 14.6 & 19.2 & 16.8 & 24 \\
 & \PSHI-J (VaR) & 16.7 & 20.3 & 16.1 & 17.0 & 17.0 & 24.3 & 17.6 & 13 \\
 & \PSHI-MVaR & 17.0 & 22.4 & 17.4 & 17.5 & 17.1 & 23.0 & 18.5 & 18 \\
 & \PSHI-U (union rule) & 25.4 & 23.6 & 25.7 & 25.1 & 25.1 & 20.5 & 23.0 & 20 \\
 & \MARS & 17.6 & 18.8 & 18.4 & 18.3 & 17.2 & 13.7 & 19.0 & 137 \\
 & worst-case NEHVI & 19.7 & 17.2 & 20.2 & 20.0 & 19.1 & 14.3 & 21.0 & 126 \\
\midrule
stochastic & \PSHI-E & 11.1 & 19.2 & 12.5 & 11.2 & 10.9 & 18.7 & 12.1 & 21 \\
or nominal & expectation NEHVI & 12.5 & 14.3 & 12.7 & 12.7 & 12.7 & 12.8 & 13.3 & 103 \\
 & nominal qNEHVI & \textbf{9.7} & 15.7 & 10.4 & \textbf{9.8} & \textbf{9.9} & 16.0 & \textbf{10.4} & 44 \\
\midrule
added in the & path-wise EHVI, common shock & 12.2 & \textbf{7.0} & \textbf{8.6} & 11.9 & 13.2 & 16.7 & 11.4 & 10 \\
third campaign & shared-draw moment NEHVI & 11.3 & 9.0 & 10.5 & 11.0 & 12.0 & \textbf{10.1} & 11.2 & 117 \\
 & RMOBO-IU & 15.4 & 10.6 & 12.4 & 15.2 & 15.8 & 16.9 & 15.6 & 90 \\
 & ERGO-II & 15.7 & 13.3 & 15.2 & 15.7 & 15.7 & 12.4 & 15.2 & 193 \\
 & independent-VaR NEHVI & 14.9 & 14.8 & 15.2 & 15.6 & 14.5 & 11.4 & 16.8 & 177 \\
\midrule
inserted & \PSHIJcs & 20.8 & 11.8 & 18.0 & 20.8 & 21.0 & 22.6 & 19.1 & 17 \\
inserted & \PSHI-F & 16.2 & 11.6 & 12.7 & 16.2 & 16.6 & 20.3 & 15.6 & 20 \\
\bottomrule
\end{tabular}
\end{table}

\begin{table}[tbp]
\centering\scriptsize
\caption{\PSHI-J and \PSHIJcs\ against the main comparators in the two realizability regimes, on the path-wise CVaR. The $r<M$ block consists of six configurations of three functions, namely ToyRobust, GMM$_3$ at $\alpha\in\{0.9,0.8,0.7\}$ and GMM$_4$ at $\alpha\in\{0.9,0.8\}$, and the $r\ge M$ block consists of the other $48$ problems. In each cell, the first number counts the problems on which the first method has the higher seed mean, out of those on which both methods were run and the pair is not identically zero. In parentheses are given the significant wins and losses of the first method, counted by block, each problem being tested with a two-sided Wilcoxon signed-rank test, paired by seed, with the Holm adjustment over all problems of the comparison at $5\%$. The last entry is the median relative difference, a comparator that scores zero on every seed being counted as the largest difference. Scripts \texttt{stage3\_tables.py} and \texttt{report\_now\_v298.py}.}
\label{tab:regime}
\setlength{\tabcolsep}{3pt}
\begin{tabular}{@{}l llll@{}}
\toprule
 & \multicolumn{2}{c}{$r<M$ (6 problems)} & \multicolumn{2}{c}{$r\ge M$ (48 problems)} \\
\cmidrule(lr){2-3}\cmidrule(lr){4-5}
 & independent draws & common shock & independent draws & common shock \\
\midrule
\multicolumn{5}{@{}l}{\emph{\PSHI-J against}} \\
\MARS & 6/6 (2/0), $+15.5\%$ & 3/6 (1/1), $+4.3\%$ & 22/38 (10/11), $+0.6\%$ & 22/38 (9/8), $+1.0\%$ \\
shared-draw moment NEHVI & 2/6 (1/0), $-5.7\%$ & 0/6 (0/6), $-19.0\%$ & 16/38 (7/12), $-0.2\%$ & 11/38 (6/20), $-1.9\%$ \\
nominal qNEHVI & 1/6 (0/1), $-14.6\%$ & 4/6 (0/0), $+4.5\%$ & 15/48 (7/15), $-1.7\%$ & 22/46 (10/16), $-0.1\%$ \\
\PSHI-E & 1/6 (0/4), $-5.7\%$ & 5/6 (3/0), $+15.9\%$ & 15/47 (8/16), $-0.9\%$ & 23/46 (10/8), $+0.1\%$ \\
\midrule
\multicolumn{5}{@{}l}{\emph{\PSHIJcs\ against}} \\
\PSHI-J & 0/6 (0/6), $-19.1\%$ & 6/6 (6/0), $+75.7\%$ & 9/47 (1/20), $-2.6\%$ & 29/46 (15/3), $+0.3\%$ \\
\MARS & 2/6 (1/3), $-9.6\%$ & 6/6 (6/0), $+70.7\%$ & 16/38 (9/14), $-0.5\%$ & 22/38 (18/10), $+0.7\%$ \\
shared-draw moment NEHVI & 1/6 (1/5), $-22.5\%$ & 6/6 (5/0), $+42.2\%$ & 11/38 (6/24), $-2.8\%$ & 18/38 (12/13), $-0.1\%$ \\
path-wise EHVI, common shock & 0/6 (0/6), $-14.9\%$ & 2/6 (1/0), $-5.3\%$ & 12/38 (6/20), $-2.9\%$ & 17/38 (8/13), $-0.1\%$ \\
\bottomrule
\end{tabular}
\end{table}

\emph{The ranking of the methods depends on the yardstick.} Under independent draws, the six methods ranked above \PSHI-J all optimize an expectation, nominal qNEHVI being first, and among the risk-averse methods \PSHI-J has the best rank (Table~\ref{tab:ranks}). Under the common shock, which is the yardstick on which the robust claim is to be assessed, the best ranks are obtained by the two stochastic references that share the draw, while nominal qNEHVI and \PSHI-E fall much lower and \PSHI-J is tenth. On the union-MVaR yardstick, it is the moment and value-at-risk forms of NEHVI that rank best. On every yardstick, the hypothesis of equal ranks is rejected by the Friedman test \citep{demsar2006statistical} with $p<10^{-75}$. With as many as $40$ methods, however, the Nemenyi test separates two methods only if their average ranks differ by at least $9.6$, and under the common shock the two leading methods are hence separated from \MARS, but not from \PSHI-J. The path-wise CVaR and the union yardstick agree on the winner on no more than $16$ of the $44$ problems, the median Kendall $\tau$ between their rankings of the methods being $0.72$ \citep{kendall1938new}.

\emph{The strongest comparators share the draw.} The two methods that are best under the common shock evaluate their acquisition function with one noise realization shared by all designs, and neither of them makes use of a lower-tail risk. The path-wise EHVI with a common shock is the greedy step of $V_\E$ under one shared draw, the target proposed by \citet{trappler2026expected}. In the shared-draw moment NEHVI, which we developed for this study, the same standard-normal multiple of the perturbation spread is applied to all designs by the outcome model. Under the common shock, each of the two performs better than \PSHI-J on $33$ of the $44$ problems, with many more significant wins than losses, and better than \MARS\ on $37$ of the $43$ (Figure~\ref{fig:main}c). Under independent draws, the EHVI and \PSHI-J are level and the moment NEHVI is slightly ahead.

\emph{The coupling assumed by the acquisition has to match the yardstick.} In the ablation study, \PSHIJcs\ was found to be better than the main method under the common shock by $19$ to $120\%$ on ToyRobust and the four GMM problems, and this on all $20$ seeds of each, whereas under independent draws it was worse by $4$ to $30\%$ on the same problems. It was then run on all $54$ problems, under a rule with two conditions that had been fixed in advance. According to this rule, \PSHIJcs\ has to be better on most of the problems under the common shock and to have more significant wins than losses, first in the comparison with the independent form and then in the comparison with the shared-draw moment NEHVI. Both conditions were satisfied, but the second one only narrowly ($24$ of $44$ problems, sign test $p=0.65$). Once inserted in the field as a $41$st method, it is ranked fourth under the common shock, behind three stochastic-optimization references, and second on the problems with $r<M$. Against \MARS\ it is better on $28$ of the $44$ problems, but under independent draws it is worse than the independent form on $44$ of the $53$. Hence \PSHIJcs\ is our main form when the designs are implemented under a shared shock, whereas the independent form remains the main form when they are implemented independently.

\emph{Against the references of the second campaign, the ranking changes in the predicted direction when the noise is shared.} When one goes from independent to shared noise, the relative performance of \PSHI-J improves against nominal qNEHVI on $31$ of the $51$ problems (sign test $p=0.16$) and against \PSHI-E on $37$ of the $52$ ($p=0.003$). Among the ten methods of the second campaign, \PSHI-J moves from the third to the second place, while expectation NEHVI moves ahead of it. Before that campaign, it had been predicted by us that the robust forms would perform better than the stochastic ones under the common shock. This prediction is satisfied by \PSHI-J alone, and only against these two references, not against the whole field (second finding).

\emph{\PSHI-J and \MARS\ perform comparably on the path-wise measure, and \PSHI-J needs a fifth of the time per run.} \PSHI-J performs better on $28$ of the $44$ problems under independent noise and on $25$ under the common shock, with medians of about $+1\%$ and about as many significant losses as wins. One run of \PSHI-J took a median of $26$ minutes and one of \MARS\ $137$ minutes at the value $n_w=32$ of the benchmark. The ratio is only approximate, since run times of one and the same configuration varied widely between batches of the cluster. With $n_w=8$, which does not reduce the performance of \MARS\ on the two problems with a sweep, \MARS\ still needs $3.5$ and $2.5$ times as long there. On the union-MVaR yardstick, \MARS\ is ranked fifth and every \PSHI\ form twenty-first or worse, so in rank each method performs best on the yardstick that it optimizes.

\emph{The risk premium is small on most problems.} On the $38{,}405$ final collections with $V_\E>0$, the median of the premium $\theta$ of Theorem~\ref{thm:premium} is $0.043$, and its median per problem lies below $0.10$ on $40$ of the $54$ problems. It follows that on most of the suite ($44$ of the $54$ problems for its own collections) the collection of \PSHI-E is guaranteed to reach about $0.9\,(1-e^{-1})$ of the CVaR optimum, the error terms of the theorem apart. On C2-DTLZ2, MW7 and SRN under hard masking, on the other hand, the guarantee is in most cases empty, the median premium there being $1$, because the worst tenth of the builds is infeasible in $54\%$, $92\%$ and $99\%$ of the final collections.

\emph{\PSHI-J improves on \PSHI-CVaR under the common shock and performs comparably under independent noise.} Under the common shock \PSHI-J is better on $36$ of the $52$ problems (sign test $p=0.008$), and under independent noise on $30$ of the $54$ ($p=0.50$). Taking the risk last, as predicted in Section~\ref{sec:pshi}, thus helps under shared draws, but not under independent ones.

\emph{The union rule does not lead to a good acquisition.} Used as an acquisition, the union rule of the yardstick gives \PSHI-U. This method performs significantly worse than \PSHI-J on the path-wise measure on $37$ of the $53$ problems, and it does not perform better than \PSHI-J even on the union-MVaR yardstick ($12$ significant wins, $17$ losses).

\emph{Under independent noise, the advantage over \MARS\ is concentrated on the $r<M$ problems.} Table~\ref{tab:regime} divides the problems by the realizability regime of Section~\ref{sec:realizability}, and the $r<M$ block consists of six configurations of three functions. There \PSHI-J is better than \MARS\ in all six cases under independent noise, with a median difference of $+15.5\%$, and in three of the six under the common shock. In this regime, the thresholds optimized by \MARS\ are almost all unattainable (Theorem~\ref{thm:support} for GMM$_4$, Theorem~\ref{thm:generic} for ToyRobust and GMM$_3$), and under independent noise it ends with the worse realized front. In a controlled test, in which the noise rank is lowered on three other configurations, the effect of the rank is found to depend on the function. On the problems with $r\ge M$, no clear difference between the two methods on the path-wise measure is seen under either noise model, while on the union yardstick \MARS\ is ranked ahead of \PSHI-J in both regimes. Under the common shock on the problems with $r<M$, sixteen methods are ranked ahead of \PSHI-J, and the two best methods of the field perform better than it on all six configurations. Most of this difference is recovered by \PSHIJcs, which is ranked second in this regime ($2.3$ among $41$, behind the common-shock EHVI with $1.3$).

\emph{The share of the noise can also be matched.} \PSHI-F was run with $\lambda=1/2$ on the $52$ problems with a Gaussian law. On the factor yardstick, which has the same share, it was better than \PSHI-J on $31$ and better than \PSHIJcs\ on $41$ of the $51$ problems, and it did not have any significant loss against these two forms. Against \MARS\ there were $21$ significant wins and $12$ significant losses, and \PSHI-F was better on $28$ of the $43$ problems. In the field, as a $41$st method, it takes the fifth place on its own yardstick and the fourth under the common shock, but only the eleventh under independent draws (Figure~\ref{fig:main}a). It had been laid down beforehand that \PSHI-F was to become the default form only if its seed mean came within $2\%$ of that of the better limiting form on all three path-wise yardsticks, on three quarters of the problems. Since this was the case on $30$ of the $52$ problems only, the two limiting forms remain the ones recommended, \PSHI-F being of use where the share is known.

\paragraph{Ablations.} Seven ingredients were removed or replaced one at a time on eight problems. Under independent noise, one direction instead of $64$ leads to a significant loss on seven of the eight problems, with similar losses in both regimes, so the gain over single-scalarization rules is due to the direction average. Under the common shock, the single direction gains significantly on three of the five ToyRobust and GMM problems. The Chebyshev degree leads to smaller losses, and, contrary to our hypothesis, these losses are not larger where $r<M$. The direction law improves the estimator but not the search.

\paragraph{Risk level.} In order to study the effect of the risk level, GMM$_3$ was also run at $\alpha=0.7$ and $0.8$, and GMM$_4$ at $\alpha=0.8$. Both problems have $r<M$, and all other settings were left unchanged. The order of the methods was the same at every level. With independent draws, \PSHI-J had a higher mean than \MARS, and with a common shock this was the case for \PSHIJcs, whereas \MARS\ was better on the union yardstick. On GMM$_3$, all of these differences become larger if $\alpha$ is increased. For example, the lead of \PSHI-J over \MARS\ under independent draws is $1.2\%$ at $\alpha=0.7$, $9.7\%$ at $\alpha=0.8$ and $57.1\%$ at $\alpha=0.9$. On GMM$_4$, only the difference under the common shock increases.

\section{Discussion}
\label{sec:discussion}

\paragraph{What the campaigns show.} Before the experiments, it was expected that shared noise would reverse the advantage that the stochastic reference methods had in the first campaign, but this was observed only in part (fourth finding). Under the common shock, the best results were obtained by the comparators that share the draw inside their acquisition function, although they do not use any lower-tail risk, and the rank of \PSHI-J dropped from seventh to tenth among the $40$ methods. These results show that the noise coupling should be considered part of the specification of a robust method. Like the yardstick, it has to correspond to the way in which the designs will be implemented, and for the problems considered here its influence was larger than that of the choice of risk functional. The common-shock EHVI, which was run after the rule for \PSHIJcs\ had been fixed, optimizes the mean, and yet it performed at least as well as \PSHIJcs\ on the common-shock CVaR, its slight lead not being significant. This cannot be explained by a small premium, since over the $44$ problems on which both methods were run the relative difference between them is not related to the risk premium $\theta^{\mathrm{cs}}$ of the problem under the common shock (rank correlation of \citet{spearman1904proof} $-0.05$, $p=0.76$), and on the $22$ problems with a premium above the median \PSHIJcs\ was better on $11$, with $4$ significant wins and $3$ losses. Therefore, the argument for the tail risk relies on the guarantees provided by $J$, namely that every scored point is realized and that the risk is coherent, and not on a margin observed in this benchmark. The conclusion that can be drawn from the campaigns without any qualification is that the choice of yardstick is part of the claim. As was seen in the first finding, the methods which summarize each design separately are favored by the union-MVaR yardstick, and other methods by the path-wise measure. According to Theorem~\ref{thm:commutation}, the gap $Q-U$ corresponds to the credit given to designs that fail independently, and on the $11{,}094$ final collections with three or more objectives this gap amounts to a median of $21\%$ of the union score. Under independent noise, the two yardsticks lead to opposite conclusions on all six configurations in which almost all MVaR thresholds are unattainable ($r<M$), whereas they agree in most of the cases where the thresholds are attainable ($28$ of the $37$ problems on which both separate the two). In the controlled test, in which all rank-deficient arms have $r<M$, the two yardsticks agree on every arm, which means that unattainable thresholds alone do not explain the disagreement.

\paragraph{Limitations.} The first limitation concerns problems with constraints. If the constraints are enforced by hard masking and only a few designs are feasible, the risk-averse forms do not receive any signal which would lead them to the feasible region. In the case of WeldedBeam, the final results of these forms were worse than those of the comparators, and most of this difference disappeared when feasibility weighting was used instead of masking. Batch sizes with $q>1$ were not tested, and the effect of the number of directions $L$ on the trade-off between variance and cost, and in the case of \PSHI-J also on the target, is only known empirically. The result for $r<M$ is based on three low-dimensional functions and was obtained under independent noise, while under the common shock the comparison with \MARS\ on the six configurations was evenly split. All problems of the benchmark have at most four objectives. In the controlled test, the arms do not only have a different noise rank but also a different total noise variance. The shared-factor form can only be used if the law is Gaussian with mean zero, and it is not known how its tail value behaves between the two limiting cases. On DH3, only $1.2\%$ of a probe sample dominate the reference point, so that the comparison on this problem is weak. The benchmark demonstrates the value of matching the coupling, but it does not show a separate value of the tail risk. Finally, the greedy guarantee only applies to the risk-neutral form, whereas no greedy ratio exists for the risk-averse forms (Theorem~\ref{thm:noratio}), for which Theorem~\ref{thm:premium} states what the risk-neutral form guarantees.

\section{Conclusions and future research}
\label{sec:conclusion}
In this paper it has been argued that a robust multi-objective measure should score only outcomes that occur, score them jointly, and use a coherent risk functional. It was shown that the realized-front hypervolume under a lower-tail CVaR over builds satisfies all three requirements, whereas the union of MVaR sets satisfies none, and that the hypervolume of a single design's MVaR set is not a quantile of anything the design produces. Via the hypervolume-scalarization identity, the correct measure can be written as the expectation of a scalar, and its greedy step as a one-dimensional expected improvement, which is exact, cheap and optimized by gradients without relaxation. The identity also explains the good performance of \MARS, a special case with the wrong degree, and indicates which direction law should be used.

The results of the experimental campaigns also indicate which method should be preferred in which situation. If the designs are implemented independently, we recommend \PSHI-J among the risk-averse methods. It obtained the best rank in this group. On the six configurations in which the noise has fewer dimensions than there are objectives, it was better than \MARS\ in all cases (Table~\ref{tab:regime}), and on the other problems the two methods performed comparably on the path-wise measure, while \PSHI-J only required a fifth of the time per run. On the union yardstick, however, \MARS\ has the better rank, so that the choice between the two methods also depends on the yardstick that is adopted. For designs which are all exposed to the same shock, the recommended form is \PSHIJcs, and \PSHI-F can be used if the share of the common noise is known. In each of these settings, however, the best rank was not obtained by a risk-averse method but by one that optimizes an expectation, and in the settings with shared noise it was one that also shares the draw inside the acquisition. Together with the ablations, this indicates that the coupling inside the acquisition, if it matches the implementation and the yardstick, has a larger influence than the risk functional, the direction average or the degree.

As to further research, the experiments should be repeated with more than four objectives, where the regime $r<M-1$ of Theorem~\ref{thm:support}, in which almost no MVaR threshold is attainable, covers noise of more dimensions. The batch form has not been run with $q>1$ so far. It should also be analyzed how the estimate of $J$ depends on the number $L$ of directions, because the risk is taken after the average over the directions in this case. For problems with constraints, the hard masking could be replaced by a smooth model of the constraints inside the realized front, so that the risk-averse forms receive a signal toward feasibility. It also remains to be shown that the tail risk has a value of its own, in addition to that of the matched coupling, because the benchmark does not show this. Suitable test problems would be those where the lower tail of the realized hypervolume is much worse than the mean, as is the case for heavy-tailed noise or for designs that fail seldom but then badly. The freeze-drying process mentioned in the introduction would be an example from practice. Since Theorem~\ref{thm:noratio} denies the risk-averse forms a greedy ratio, guarantees of some other kind are wanting, and lookahead acquisitions, which the identity puts within reach, are as yet untried. The shared-factor form might be extended to laws that are not Gaussian, and the preferences of the decision maker might enter through the direction law, inasmuch as a law that favors a part of the front weights the hypervolume toward that part.

Throughout, the law of the perturbation has been taken as known. Were it unknown, and nothing but replicated noisy outcomes to be had, the robust summary of each design would have to be learned from those outcomes, although for several objectives there is no canonical multivariate quantile to be learned \citep{serfling2002quantile}. The vector of coordinatewise quantiles, like an MVaR threshold, need not be an outcome at all, whereas almost all center-outward quantiles of \citet{hallin2021distribution}, the values of an optimal transport map from the uniform law on the unit ball to the outcome law, lie in the support of that law. The risk of the realized front depends, moreover, on how the designs of one build fail together, which the outcomes of single designs do not reveal, so that the coupling would have to be assumed. Between a known and an unknown law there lies the case in which the law is known only to belong to a set, as in distributionally robust Bayesian optimization \citep{kirschner2020distributionally}, the set being given, for example, by an interval for the scale of the noise, a choice among tail families and a range for its dependence. The risk of the realized front could then be taken in the worst case over the set, and it would remain to be determined at which laws of the set this worst case is attained.

\appendix
\renewcommand{\theequation}{\thesection.\arabic{equation}}\setcounter{equation}{0}
\section{Proofs}\label{app:proofs}

\subsection{Proofs for Section~\ref{sec:realizability}}\label{app:proof-realizability}

\begin{proof}[Proof of Theorem~\ref{thm:support}]
By Assumption~\ref{ass:lipschitz}, the map $g_x=f\circ T(x,\cdot)$, which assigns to a perturbation its outcome, is Lipschitz on $\XiSet$. It is a well-known fact that Lipschitz maps do not increase the Hausdorff dimension \citep{falconer2003}, and therefore $\dimH g_x(\XiSet)\le r$. Now, if the dimension of a set is less than $M-1$, its $\Hm$-measure vanishes. This is the case for $g_x(\XiSet)$ if $r<M-1$, so that $\Hm(g_x(\XiSet))=0$ and also $\Hm(g_x(\XiSet)\cap\partial\mathcal L_\alpha(x))=0$. The boundary can be described by a function on the hyperplane $H=\{u\in\R^M:\ \sum_mu_m=0\}$. For $u\in H$, we define $\phi(u)=\sup\{s:\ u+s\mathbf 1\in\mathcal L_\alpha(x)\}$, which is finite, since the level set is a nonempty lower set that is bounded above. Whenever $u+s\mathbf 1\in\mathcal L_\alpha(x)$ and $u'\in H$, the point $u'+(s-\|u'-u\|_\infty)\mathbf 1\preceq u+s\mathbf 1$ belongs to the lower set as well, and hence $\phi$ is $1$-Lipschitz in the maximum norm. Since $z\mapsto P(y_x(\xi)\succeq z)$ is upper semicontinuous, the level set is closed, and its boundary is accordingly the graph $\{u+\phi(u)\mathbf 1:\ u\in H\}$, of dimension $M-1$. If $\HV(\MVaR_\alpha(x))>0$, the level set contains some $z^*\succ\refpoint$, and by the Lipschitz property the points of the graph above a neighborhood of the projection of $z^*$ onto $H$ lie above $\refpoint$ too. Their $\Hm$-measure is positive, for the orthogonal projection onto $H$, which does not increase $\Hm$, maps them onto an open subset of $H$. Under feasibility masking, $g_x$ need not be Lipschitz on the whole of $\XiSet$, but it is Lipschitz on each of countably many pieces, and since the Hausdorff dimension is countably stable, the bound continues to hold in this case.
\end{proof}

\begin{proof}[Proof of Theorem~\ref{thm:generic}]
Let $\Phi(z)=P(y_x(\xi)\succeq z)$. If the marginals have no atoms, then $\Phi$ is continuous, because $|\Phi(z')-\Phi(z)|\le\sum_mP(y_{x,m}\text{ between }z_m\text{ and }z'_m)$. A point $z$ at which $\Phi(z)>\alpha$ lies, by continuity, in the interior of $\mathcal L_\alpha(x)$, and the level set being closed, one has $\partial\mathcal L_\alpha(x)\subseteq\{\Phi=\alpha\}$, so that $h(\xi)=\alpha$ holds at every attainable point $y_x(\xi)\in\partial\mathcal L_\alpha(x)$. We now apply the theorem of Sard \citep{sard1942} to the $C^{M-1}$ function $h$ on the $(M-1)$-dimensional $C^{M-1}$ manifold $\XiSet^\circ$, which shows that the critical values of $h$ form a set of Lebesgue measure zero. Therefore, for almost every $\alpha$, the level set $\{\xi\in\XiSet^\circ:h(\xi)=\alpha\}$ is either empty or an embedded $C^1$ submanifold of dimension $M-2$, and the image of such a submanifold under the Lipschitz map $y_x$ has $\Hm$-measure zero \citep{falconer2003}. The part of the level set which lies in $\XiSet\setminus\XiSet^\circ$ has an $\Hm$-null image by assumption. In the case $M=2$, the level set of a regular value is discrete, i.e., its points are isolated.
\end{proof}

\begin{proof}[Proof of Proposition~\ref{prop:single}]
Let $Y=f(T(x,\xi))$ and $\bar z_m=\sup\{z_m:\ z\in\MVaR_\alpha(x)\}$. The first claim is nothing but the definition of the componentwise supremum. The $\alpha$-level set $\{z:\ P(Y\succeq z)\ge\alpha\}$ is a lower set, and it contains a point whose $m$-th coordinate is $t$ if and only if $P(Y_m\ge t)\ge\alpha$. It follows that the largest $m$-th coordinate of the level set is equal to $\VaR^-_\alpha[Y_m]$, and since a maximal element of the set attains this value, we get $\bar z_m=\VaR^-_\alpha[Y_m]$. Assume now that $\bar z$ belongs to the level set. It then dominates every point of $\MVaR_\alpha(x)$, that is, every non-dominated point of the level set, which is only possible if $\MVaR_\alpha(x)=\{\bar z\}$. If, on the contrary, it does not belong to the level set, then $P(Y\succeq\bar z)<\alpha$ by definition. Now the region $\bigcup_{z\in\MVaR_\alpha(x)}\{y:\ y\preceq z\}$ is dominated by $Y$ if and only if $Y$ dominates every point of $\MVaR_\alpha(x)$, that is, if and only if $Y\succeq\bar z$. Except in the case $\MVaR_\alpha(x)=\{\bar z\}$, the probability of this event is smaller than $\alpha$.
\end{proof}

\begin{proof}[Proof of Proposition~\ref{prop:union}]
The first two statements are Theorems~\ref{thm:radial} and~\ref{thm:commutation}. For the third statement, we place the outcomes on the diagonal, so that an outcome at height $Z$ has the hypervolume $Z^M$. For one design with a continuous and non-degenerate $Z$ we then have $U_{\VaR}=\VaR^-_\alpha[Z^M]>\CVaR^-_\alpha[Z^M]=J_{\CVaR}$. Now consider two independent designs with $Z=1$ with probability $p$ and $Z=0$ otherwise, where $1-\sqrt{1-\alpha}<p<\alpha$. Each of them has quantile zero, so that $U_{\VaR}=0$, whereas the better of the two fails with probability $(1-p)^2<1-\alpha$, which gives $J_{\CVaR}=1-(1-p)^2/(1-\alpha)>0$.
\end{proof}

\subsection{Proofs for Section~\ref{sec:scalarization}}\label{app:proof-scalarization}

\begin{proof}[Proof of Proposition~\ref{prop:gain}]
Since $\max(a,b)^M-a^M=(b^M-a^M)_+$ holds for all $a,b\ge0$, the claim is obtained by applying Theorem~\ref{thm:identity} to $X\cup\{x\}$ and to $X$ under the same draws.
\end{proof}

\subsection{Proofs for Section~\ref{sec:radial}}\label{app:proof-radial}

\begin{proof}[Proof of Theorem~\ref{thm:radial}]
Let $z=\refpoint+t w$ be a point on the ray. Then $s_w(y)\ge t$ holds if and only if $y\succeq z$, and consequently $P(y_x\succeq z)\ge\alpha$ holds if and only if $t\le\VaR^-_\alpha[s_w(y_x)]$. Next, we note that the radial function of a union of lower sets is equal to the maximum of the individual radial functions, and that, by the identity in polar coordinates on which (\ref{eq:scal}) is based, the volume of a lower set above $\refpoint$ is equal to $\cM\,\E_w[\text{radial}^M]$, where $\VaR[S]^M=\VaR[S^M]$ holds by monotonicity.
\end{proof}

\begin{proof}[Proof of Theorem~\ref{thm:commutation}]
(i) Since $\max_iS^{(i)}_w\ge S^{(j)}_w$ holds for every $j$ and every $\xi$, the monotonicity of $\rho$ gives $\rho[\max_i S^{(i)}_w]\ge\max_j\rho[S^{(j)}_w]$. (ii) This is Jensen's inequality for the average over $w$ \citep{perlman1974jensen}, which can be used because $\rho$ is concave and positively homogeneous. (iii) The CVaR has all of these properties. (iv) If design $j$ dominates all others, then $\max_iS^{(i)}_w=S^{(j)}_w$ holds with probability one, and the two sides of the inequality in (i) are equal. (v) The quantiles of comonotone variables add up \citep{dhaene2002concept}. The same is true for the CVaR, because it is an average of quantiles. For these two functionals, the average over $w$ can therefore be exchanged with $\rho$, which means that both sides of (ii) are equal.
\end{proof}

\subsection{Proofs for Section~\ref{sec:pshi}}\label{app:proof-pshi}

\begin{proof}[Proof of Theorem~\ref{thm:guarantee}]
The first statement follows from Lemma~\ref{lem:structure}(ii) together with the bound for the approximately greedy maximization of monotone submodular functions \citep{nemhauser1978,krause2014}. In order to bound the variance, we condition on the directions, which are shared by all $S$ paths, and use the law of total variance \citep[Section~4.4]{casella2024statistical}. Given the directions, the paths are independent, the directions themselves are independent as well, and each term is bounded by $\cM B^M$.
\end{proof}

\begin{proof}[Proof of Theorem~\ref{thm:noratio}]
Without loss of generality the volume of the outcome box may be taken to be unity. Of the three designs, $x_1$ and $x_2$ are supposed to be built independently of one another, each of them yielding with probability $p$ the corner outcome, by which the whole box is dominated, and the reference point in the contrary case, while the third, $x_3$, yields under every draw one and the same outcome, of hypervolume $\eta$. Let us consider in the first place a single $x_i$, where $i\in\{1,2\}$. Inasmuch as its mass of failure, $1-p$, exceeds the mass $1-\alpha$ of the tail, the worst fraction $1-\alpha$ of the builds is composed of failures alone, whence $J_{\CVaR}(\{x_i\})=0$, and as $P(H\ge z)=p<\alpha$ holds for each $z>0$, one has likewise $J_{\VaR}(\{x_i\})=0$. The pair $\{x_1,x_2\}$ fails as a whole only with the probability $(1-p)^2<1-\alpha$, so that its tail comprises all of the failures together with successes for the remaining mass. In consequence one has $J_{\CVaR}(\{x_1,x_2\})=1-(1-p)^2/(1-\alpha)$, and in view of $P(H\ge1)=1-(1-p)^2>\alpha$ also $J_{\VaR}(\{x_1,x_2\})=1$. If, on the other hand, the third design is joined to one of the two others, so as to form $\{x_3,x_i\}$, the hypervolume is equal to $1$ with probability $p$ and to $\eta$ with the complementary probability, and since the tail, of mass $1-\alpha$, lies wholly within the failures, either functional assumes the value $\eta$. The greedy algorithm, beginning with the empty collection, is accordingly confronted with the gains $0$, $0$ and $\eta$, so that it chooses $x_3$, after which the gain of $x_1$, as well as that of $x_2$, remains $0$. Finally, for every subset, each $\max_iS^{(i)}_w$ is a nondecreasing function of a single event, namely the event that one of the designs of the subset among $x_1,x_2$ succeeds, because the corner dominates every outcome. These variables are thus comonotone across the directions, and consequently $Q_\rho=J_\rho$ holds on every subset for both functionals, as they are comonotone additive (this is the case of equality in Theorem~\ref{thm:commutation}). The theorem is therefore also true for $Q_{\CVaR}$ and $Q_{\VaR}$, i.e., for the targets of \PSHI-CVaR and \PSHI-MVaR.
\end{proof}

\begin{proof}[Proof of Theorem~\ref{thm:premium}]
The first statement is the definition of $\theta$ and $\CVaR^-_\alpha\le\VaR^-_\alpha$. Theorem~\ref{thm:guarantee} gives $\E[V_\E(X^\E_N)]\ge(1-e^{-1})\max_{|S|\le N}V_\E(S)-N(\varepsilon+2\delta)$. Since $\CVaR^-_\alpha[Z]\le\E[Z]$ for every $Z$, $\max_SV_\E(S)\ge\max_SJ_{\CVaR}(S)$. Since $\E[Z]\ge q\,P(Z\ge q)\ge\alpha q$ for the lower $\alpha$-quantile $q=\VaR^-_\alpha[Z]$ of a nonnegative $Z$, $\max_SV_\E(S)\ge\alpha\max_SJ_{\VaR}(S)$.
\end{proof}

\section*{Declarations}
\paragraph{CRediT authorship contribution statement.} Alireza Hosseinzadeh: Conceptualization, Methodology, Software, Formal analysis, Investigation, Visualization, Writing -- original draft. Mauricio A.\ \'Alvarez: Supervision, Writing -- review and editing. Richard Allmendinger: Supervision, Writing -- review and editing.
\paragraph{Funding.} The authors gratefully acknowledge funding from UK Research and Innovation (UKRI) through the Economic and Social Research Council (ESRC), under the ESRC Centre for Doctoral Training in Data Analytics and Society, grant reference ES/P000401/1. The authors also thank Biopharm Services Ltd.
\paragraph{Declaration of competing interests.} The authors declare that they have no known competing financial interests or personal relationships that could have appeared to influence the work reported in this paper.
\paragraph{Data availability.} We release the code under the MIT license at\\ \url{https://github.com/alireza-hosseinzadeh/pathwise-robust-mobo}, together with the configuration of every run, the per-seed result summaries and the analysis scripts. We will archive the release used for the reported runs with a DOI.

\paragraph{Use of generative AI.} During the preparation of this work, the authors used Grammarly to polish the text and Claude to debug and test the code, as well as to derive and verify proofs. After using these tools, the authors reviewed and edited the content as needed and take full responsibility for the content of this article.

\bibliography{refs}

\end{document}